\documentclass[10pt,twocolumn,letterpaper]{article}
\usepackage[pagenumbers]{cvpr}

\def\confName{CVPR}
\def\confYear{2027}

\usepackage{amsmath,amsfonts,bm}

\def\eqref#1{equation~\ref{#1}}

\def\1{\bm{1}}

\DeclareMathAlphabet{\mathsfit}{\encodingdefault}{\sfdefault}{m}{sl}
\SetMathAlphabet{\mathsfit}{bold}{\encodingdefault}{\sfdefault}{bx}{n}

\definecolor{cvprblue}{rgb}{0.21,0.49,0.74}
\usepackage[pagebackref,breaklinks,colorlinks,allcolors=cvprblue]{hyperref}
\hypersetup{pdftitle={Annotation-Grounded Evaluation of Self-Generated Text Effects in Closed-Loop Streaming Video LLMs},pdfauthor={Tsz-To Wong, Tao-Ting Chen, Shyang-En Weng, Wen-Wei Tang, Hong-Han Shuai, Ching-Chun Huang}}
\usepackage{url}
\usepackage{graphicx}
\usepackage{booktabs}
\usepackage{multirow}
\usepackage{mdframed}
\usepackage[colaction]{multicol}
\usepackage{placeins}
\usepackage{stfloats}

\title{Annotation-Grounded Evaluation of Self-Generated Text Effects in Closed-Loop Streaming Video LLMs}

\author{
Tsz-To Wong$^{1}$\quad Tao-Ting Chen$^{1}$\quad Shyang-En Weng$^{1}$\\
Wen-Wei Tang$^{1}$\quad Hong-Han Shuai$^{1}$\quad Ching-Chun Huang$^{1}$\\[0.5em]
$^{1}$National Yang Ming Chiao Tung University
}

\begin{document}

\maketitle

\begin{abstract}
Streaming video LLMs can retain earlier generated text in the running context, allowing previous outputs to influence responses to new visual evidence. Existing evaluations do not isolate this dependence: supplied-history settings omit self-generated context, while end-to-end streaming scores combine visual processing with retained-output effects. We introduce an annotation-grounded protocol for evaluating closed-loop generation against human-annotated step timelines. In-loop probing reads current-step predictions at annotated times and restores the pre-query state before generation resumes. Narration judging evaluates emitted narration against the same timeline. Controlled comparisons on COIN show that retained narration can weaken current-step recognition and updating after step transitions; matched-token comparisons with human speech transcripts show that text amount alone does not explain the recognition differences. Guided by these findings, we introduce Retained-Output Contrastive Decoding (ROCD), a training-free method that contrasts predictions with and without direct access to retained outputs and caps token weights when that access raises their probabilities. Across three streaming video LLMs, ROCD improves Top-1 annotated-step probe accuracy by 5.0--10.2 percentage points and strengthens post-transition probe updating. Narration judging separately shows preferred-direction mean changes across all five criteria.
\end{abstract}

\begin{figure*}[t]
  \centering
  \includegraphics[width=\textwidth]{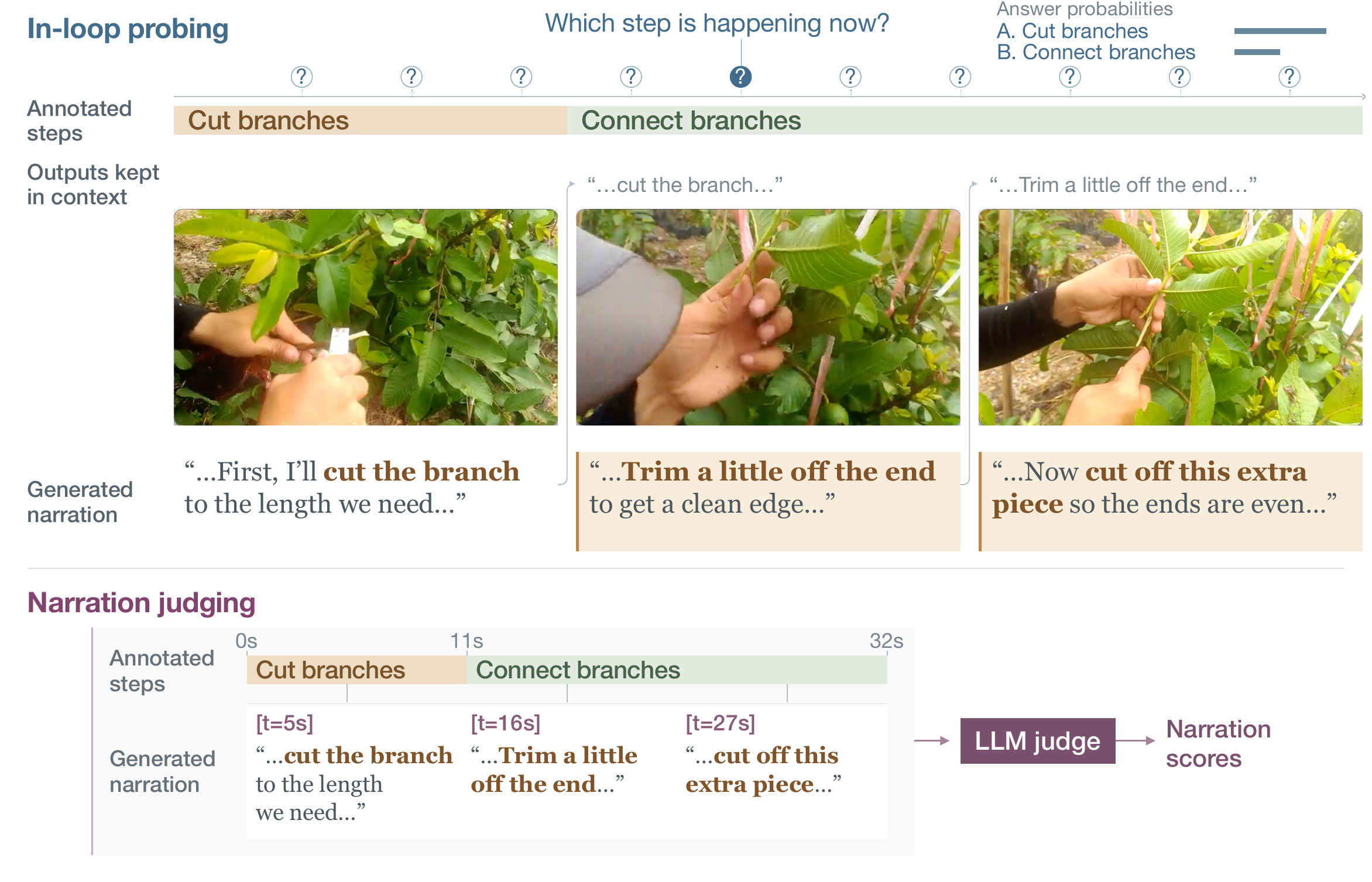}
  \caption{\textbf{Retained-output dependence and its evaluation in closed-loop streaming.}
  Earlier outputs remain in context as the video changes from cutting to connecting branches, while narration continues describing cutting.
  \emph{In-loop probing} reads current-step predictions.
  \emph{Narration judging} scores timestamped narration against the annotated step timeline.
  Narration and answer distributions are schematic.}
  \label{fig:problem-protocol}
\end{figure*}

\section{Introduction}                                                % Ch1 緒論
\label{sec:1}

Streaming video LLMs must update their predictions as new visual content arrives while maintaining information across time~\citep{zhang2024flashvstream,di2025rekv}. Several existing systems retain their own generated text in the running context as subsequent visual chunks are processed~\citep{streamingvlm2025,chen2024livecc,chen2024videollmonline,yan2026proactvl}; we refer to this setting as \emph{closed-loop generation}. Later predictions are therefore conditioned on both newly arriving visual input and retained self-generated text. Retained output can carry information across time, but it can also sustain earlier interpretations as the visual evidence changes (illustrated schematically in Figure~\ref{fig:problem-protocol}). Understanding this dependence requires measuring how retained output affects responsiveness to changing visual evidence.

Existing evaluations do not isolate the contribution of retained generated text. Benchmarks based on supplied human history or one-time video questions evaluate predictions in externally constructed contexts~\citep{chen2024livecc,li2025ovobench,fu2024videomme}; they do not include the model's own preceding output as input to later predictions. Closed-loop benchmarks retain that output and score the resulting generation~\citep{yan2026proactvl,streamingvlm2025}, but their end-to-end scores combine visual processing with the influence of retained text. Assessing that contribution calls for controlled comparisons with the same visual evidence and probe question.

In a running stream, inserting a diagnostic question can itself change the context used for subsequent generation. Moreover, recognizing the current activity when explicitly asked does not establish whether the model describes it during ongoing generation.

We introduce an annotation-grounded evaluation protocol with two complementary measurements of closed-loop generation (Figure~\ref{fig:problem-protocol}). Human-annotated step timelines provide a common reference for instructional video. \emph{In-loop probing} temporarily asks which step is taking place and reads the answer distribution. It then restores the pre-query context before generation resumes. \emph{Narration judging} evaluates emitted narration against the same timeline, distinguishing temporal misalignment from topical drift while also assessing degeneration, coverage, and coherence. Controlled experiments on COIN~\citep{tang2019coin} show that retained narration weakens current-step recognition and updating after step transitions. Matched-token comparisons of model narration and human transcript further show that text amount alone does not account for the recognition differences.

Guided by these findings, we introduce Retained-Output Contrastive Decoding (ROCD) for closed-loop generation. This training-free decoding method contrasts predictions with and without direct access to retained output, suppressing probability increases associated with that access. Across three streaming video LLMs, ROCD improves annotated-step probe readouts, while narration judging shows preferred-direction mean changes across its five criteria.

Our contributions are threefold. 1) We formulate retained-output attribution as an evaluation problem in closed-loop streaming video LLMs and introduce an annotation-grounded protocol for controlled analysis of step predictions and assessment of emitted narration. 2) We characterize how retained narration reduces responsiveness to changing visual evidence, locating its effects around step transitions and across retained-text conditions. 3) We introduce ROCD as a targeted training-free decoding method and use the protocol to evaluate its effects on step predictions and emitted narration.

\section{Related work}                                 % Ch2 背景與相關工作
\label{sec:2}

\subsection{Evaluating supplied contexts and closed-loop outputs}
\label{sec:2.3}

LiveSports-3K-CC~\citep{chen2024livecc} supplies the human commentary preceding each clip, while OVO-Bench~\citep{li2025ovobench} and Video-MME~\citep{fu2024videomme} pose questions about the video. StreamingBench~\citep{lin2024streamingbench} evaluates visual, audio-visual, and contextual understanding through questions at multiple video times; RTV-Bench~\citep{xun2025rtvbench} evaluates questions whose answers evolve with the scene. Proact-VL's Live Gaming Benchmark-Streaming~\citep{yan2026proactvl} and StreamingVLM's Inf-Streams-Eval~\citep{streamingvlm2025} instead run the generation loop, retain generated text in its running context, and score the resulting output. These scores reflect both the model's response to incoming frames and the influence of its earlier generated text.

For scoring generated content, CHAIR~\citep{rohrbach2018chair} evaluates object hallucination in captions against visual object annotations. POPE~\citep{li2023pope} and HallusionBench~\citep{liu2024hallusionbench} assess visual judgments through closed-set questions, while LLM-as-a-judge evaluation scores open-ended outputs using rubrics~\citep{zheng2023judging}.

\subsection{Retaining generated text as the video advances}
\label{sec:2.1}

Historical visual information is managed through retrieval~\citep{di2025rekv,xiong2025streamchat} or memory mechanisms such as those in Flash-VStream~\citep{zhang2024flashvstream} and MovieChat~\citep{song2024moviechat}. Generated language can also remain in the running context: StreamingVLM~\citep{streamingvlm2025} retains attention sinks~\citep{xiao2024streamingllm}, a short window of recent frames, and a longer window of text. VideoLLM-online~\citep{chen2024videollmonline}, LiveCC~\citep{chen2024livecc}, Proact-VL~\citep{yan2026proactvl}, and FlowNar~\citep{zhong2026flownar} likewise retain generated language for subsequent predictions across streaming updates.

\subsection{Contrastive decoding over visual and textual context}
\label{sec:2.2}

Repetition penalties~\citep{keskar2019ctrl} suppress repeated tokens independently of the current frames, while clearing generated text removes useful and erroneous content together. Contrastive decoding instead uses a reference distribution: the original formulation contrasts the next-token likelihoods of an expert and an amateur language model~\citep{li2023contrastive}. In multimodal settings, VCD~\citep{leng2024vcd} and M3ID~\citep{favero2024m3id} alter or remove visual input to expose language-driven predictions, while Self-Aug~\citep{im2025selfaug} adapts the contrastive filtering rule. CAD~\citep{shi2023cad} instead contrasts predictions with and without supplied textual context. RVD addresses the propagation of hallucinations from generated dialogue history by contrasting predictions with and without that history~\citep{zhong2024investigating}. ROCD targets outputs retained from earlier times in the same streaming run, using the retained-output-excluded distribution as a one-sided cap on unnormalized token weights while preserving the immediate silence probability.

\section{Evaluation Protocol:In-loop probing and narration judging}
\label{sec:3}

Our evaluation protocol combines two complementary measurements of closed-loop generation. \emph{In-loop probing} reads the model's answer distribution at annotated times while the run is in progress. \emph{Narration judging} evaluates the output emitted across the run against the annotated video timeline. The two measurements distinguish what the model answers when queried from what it produces during ongoing generation.

\subsection{Human annotations as a common reference}
\label{sec:3.1}

The protocol uses instructional-video datasets with human-annotated procedure steps, temporal boundaries, and textual step descriptions, as provided by existing benchmarks~\citep{zhou2018youcook2,tang2019coin,zhukov2019crosstask}. These annotations record which activity occurs in the video and when it occurs, providing a reference grounded in human annotation of the visual content. At a sampled video time, the boundaries identify the active step and its description. Across the complete video, the ordered annotations define a reference timeline independent of the model's generated text.

The reference activities and boundaries are supplied by the dataset and held fixed across evaluated systems and interventions. This separates the construction of the reference from the assessment of generated output: the model's narration does not determine what activity should be taking place, and the judge does not need to reconstruct the reference timeline from the video. The annotations thus provide a common basis for evaluating both current-step predictions and emitted narration.

The probe uses the step descriptions as answer options and the active step as the correct answer. The judge uses the complete timeline as the reference for evaluating the generated output. The same annotations therefore support a uniquely scored answer at each probe time and a video-level reference for narration judging. Timestamped speech transcripts provide the narration anchors described in Section~\ref{sec:3.4}.

\subsection{In-loop probing}
\label{sec:3.2}

Let $S_t$ denote the running stream state at video time $t$. At each probe time, $S_t$ is the pre-query state, and $q_t$ is the multiple-choice question asking which step is taking place, including its answer options. The probe temporarily appends $q_t$, reads $P(\mathrm{step}\mid S_t,q_t)$ from the answer distribution, and restores $S_t$ before generation resumes (Figure~\ref{fig:problem-protocol}, top). The probe interaction is not retained in the subsequent generation context, keeping diagnostic queries separate from the model's ongoing output history. Appendix~\ref{app:probe-noninterference} describes the non-interference checks.

The answer options are the video's annotated step descriptions, and the step active at the probed time is the unique correct answer. Probe accuracy is the share of probed times at which the active step receives the highest probability. The probability assigned to that step provides a second readout of the same answer distribution. Dataset-defined options give every evaluated system the same answer space, independent of how it phrases its generated output.

Within annotated segments, the probe asks the current-step question at regular intervals. Probe accuracy is computed within each video, and comparisons are paired at the video level. We report paired differences with 95\% bootstrap intervals~\citep{koehn2004bootstrap} obtained by resampling videos; a difference whose interval contains zero is \emph{within noise}. Further implementation details are provided in Appendix~\ref{app:evaluation}.

Using model likelihoods to score fixed candidate answers follows established multiple-choice evaluation practice~\citep{lin2022truthfulqa}. Treating the resulting answer probability as a continuous readout also has a precedent in work on model confidence~\citep{steyvers2025what}.

\subsection{Narration judging against the annotated timeline}
\label{sec:3.3}

For each video, the narration judge receives timestamped generated outputs together with the human-annotated step timeline and scores each output on five criteria (Figure~\ref{fig:problem-protocol}, bottom). Output timestamps and annotation boundaries use the same video clock. The judge receives no video input: its role is to assess the narration against the supplied reference, whose activity labels and temporal boundaries come from human annotation. This keeps the reference fixed while the judge evaluates semantic correspondence between the generated text and the annotated steps.

We separate temporal misalignment from topical drift because a narration can remain within the video's task while describing a step at the wrong time. \emph{Temporal misalignment} asks whether the output describes the step annotated at each time. \emph{Topical drift} asks whether its content belongs to the instructional task, independent of timing. \emph{Degeneration} scores repetition and looping. \emph{Coverage} asks how much of the annotated timeline the output covers, and \emph{coherence} scores its readability and logical flow. Reporting these criteria separately keeps changes and trade-offs across narration properties visible.

Each comparison set includes a transcript-derived anchor pair to give temporal scores an interpretable reference and test the judge's sensitivity to temporal misalignment. Section~\ref{sec:3.4} describes its construction and criterion-wise check.

Temporal misalignment, topical drift, and coherence are scored from 0 to 3; degeneration and coverage are scored from 0 to 2. Lower temporal misalignment, topical drift, and degeneration scores are preferred; higher coverage and coherence scores are preferred. Scores are interpreted only within the same comparison set rather than pooled into a common scale. Probe accuracy and target-step probability are reported separately from narration-judging scores. LLM-as-a-judge provides a methodological precedent for evaluating open-ended generated outputs~\citep{zheng2023judging}, while SummEval and G-Eval provide precedents for assessing generated text along separate quality dimensions through human and LLM judgments, respectively~\citep{fabbri2021summeval,liu2023geval}.

\subsection{Anchor construction and temporal judging}
\label{sec:3.4}

For each video, we construct the two anchors from its speech transcript. The \emph{human-transcript anchor} retains the transcript's original words and timestamps, providing a within-video reference based on human narration. The \emph{time-shifted transcript anchor} uses the same words and ordering but uniformly shifts the timestamps later. Both anchors are scored alongside anonymized model and method outputs using the same timeline, rubric, and judge prompt.

The temporal check asks whether the shifted transcript receives higher temporal misalignment while retaining its scores for topical drift, degeneration, coverage, and coherence. This criterion-wise check tests whether temporal scores respond to displacement relative to the annotated timeline while the narration's content and form remain fixed. Appendix~\ref{app:judge} reports the shift setting and criterion-wise validation results.

\section{Retained generated text affects annotated current-step recognition}
\label{sec:4}

We examine retained-output effects using paired inputs reconstructed from the same saved run. At each probe time, both inputs are encoded from an empty cache with the same visual input and probe question, while varying the retained text. Timestamped visual turns precede a single narration turn, rather than reproducing the run's original interleaving of video and narration. These comparisons measure retained-text effects under a fixed reconstruction, conditional on the saved narration. Appendix~\ref{app:fixed-run-construction} details the input construction.

\subsection{Effect on annotated current-step recognition}

The placeholder condition replaces the entire narration turn with \texttt{...}, the pause marker already used in the model's streaming narration format to indicate an interval with no narrated content. The replacement therefore uses a format familiar to the model while removing the narration's substantive content. The visual prefix remains identical across conditions, while the change in narration length shifts the positions of the subsequent probe tokens.

Across 80 videos per system, retaining the full prior narration lowers current-step accuracy by 16.3 percentage points for StreamingVLM~\citep{streamingvlm2025} and 11.0 points for LiveCC~\citep{chen2024livecc}, relative to the placeholder condition (Table~\ref{tab:ch4-comparisons}).

\subsection{Updating across step transitions}

We next examine whether the recognition deficit is accompanied by weaker updating when the activity changes. We align probe readouts to annotated step boundaries and compare the rise in new-step probability from before to after onset. The post-onset window spans 6--16 seconds after each boundary and includes only probe times at which the new step remains active.

Across 105 transitions in 59 videos, the pre-onset difference between retained narration and the placeholder is not resolved. New-step probability rises by 20.6 percentage points with the placeholder, but by only 5.5 points with retained narration. Retained narration therefore attenuates the transition-aligned rise in probability assigned to the new step. Appendix~\ref{app:phenomenon} reports the full time-window definitions, eligibility criteria, uncertainty estimates, and sensitivity analysis.

\subsection{Effects across retained-text conditions}

\begin{figure}[t]
  \centering
  \includegraphics[width=\linewidth]{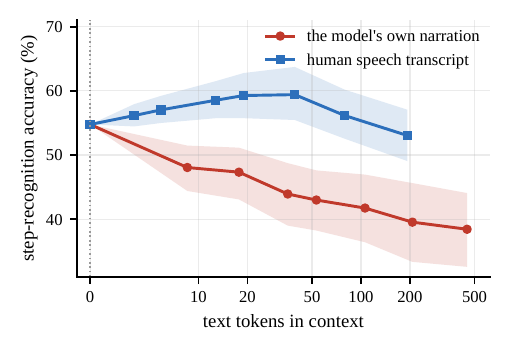}
  \caption{\textbf{Accuracy by retained-text amount.} StreamingVLM on 40 COIN videos, with token counts matched between model narration and human speech transcript. Zero tokens denotes the placeholder condition. Shading shows paired 95\% video-level bootstrap intervals relative to the placeholder.}
  \label{fig:dose}
    \vspace{-2mm}

\end{figure}

The placeholder comparison changes both the content and amount of retained text. We therefore examine whether text amount alone explains the deficit. Using the same input construction, we compare increasing amounts of saved model narration and human speech transcript from intervals preceding each probe time. Matching token counts controls text amount while allowing source and content to differ. Even the smallest tested amount of model narration yields lower accuracy than the placeholder condition, while the human-transcript condition remains near or above it over most of the tested range (Figure~\ref{fig:dose}). These different accuracy profiles show that retained-text amount alone does not account for the recognition differences.

We also test whether the deficit is confined to narration immediately preceding the probe. On a 32-video StreamingVLM subset, we vary the interval supplying the retained model text within the same reconstruction. Retaining only the latest 12 seconds lowers accuracy relative to the placeholder; excluding the latest 12 or 24 seconds likewise leaves a recognition deficit (Table~\ref{tab:ch4-comparisons}). Because these retention conditions also differ in text amount, we additionally compare recent and earlier windows at matched token counts. This comparison does not resolve a difference between the windows at the tested text amounts (Appendix~\ref{app:phenomenon}).

\begin{table}[t]
  \caption{\textbf{Retained-narration effects on step recognition.} Paired inputs are reconstructed from the same saved run. Positive differences indicate higher accuracy with the placeholder; brackets show paired 95\% video-level bootstrap intervals.}
  \label{tab:ch4-comparisons}
  \centering
  \small
  \setlength{\tabcolsep}{2pt}
  \renewcommand{\arraystretch}{1.12}
  \newcommand{\retentioneffect}[3]{\makebox[2.2em][r]{$#1$}\,\makebox[4.6em][l]{{\scriptsize $[#2,#3]$}}}
  \begin{tabular*}{\linewidth}{@{\extracolsep{\fill}}llcr@{}}
    \toprule
    Model & Retained narration & Videos & \shortstack{Accuracy difference\\(pp)\\{\scriptsize Placeholder $-$ retained}} \\
    \midrule
    StreamingVLM & \multirow{2}{*}{Full prior narration} & \multirow{2}{*}{80} & \retentioneffect{16.3}{11.8}{20.8} \\
    LiveCC & & & \retentioneffect{11.0}{6.1}{15.9} \\
    \midrule
    \multirow{3}{*}{StreamingVLM} & Exclude latest 12 s & \multirow{3}{*}{32} & \retentioneffect{18.5}{8.7}{28.5} \\
     & Exclude latest 24 s & & \retentioneffect{16.8}{8.2}{25.4} \\
     & Latest 12 s only & & \retentioneffect{8.9}{2.8}{15.2} \\
    \bottomrule
  \end{tabular*}

\end{table}

\section{Method: Retained-Output Contrastive Decoding}                     % Ch5 方法:Retained-Output Contrastive Decoding
\label{sec:5}
Retained-Output Contrastive Decoding (ROCD) is a training-free decoding method that suppresses token-probability increases associated with direct access to retained outputs while preserving the immediate speak-or-silence probability. It contrasts the closed-loop prediction with a prefix-matched view excluding direct access to retained self-generated text, and uses that reference to cap token weights. Appendix~\ref{app:rocd-illustration} provides a visual overview.

\subsection{Prefix-matched prediction views}  % §5.1 對比分佈:同一系統之開閉環視圖
\label{sec:5.1}

Let $S_t$ be the running stream state immediately before the current output, using the notation of Section~\ref{sec:3.2}. Let $R_{<t}$ denote self-generated text retained from earlier video times, and let $u_{<k}$ denote the current output prefix at decoding step $k$. The closed-loop view induces
\begin{equation}
    p_{\mathrm{CL}}(y)
    =p_\theta\!\left(y\mid S_t,u_{<k}\right),
    \label{eq:closed-loop-distribution}
\end{equation}
where the current prediction can directly access the entries in $S_t$ assigned to $R_{<t}$. Let $\Pi_{\neg R}$ retain the addressable entries not assigned to $R_{<t}$. The prefix-matched retained-output-excluded view induces
\begin{equation}
    p_{\mathrm{ROE}}(y)
    = p_\theta\!\left(y \mid \Pi_{\neg R}(S_t),u_{<k}\right).
    \label{eq:retained-output-excluded-view}
\end{equation}
The exclusion follows the provenance of the state: earlier self-generated text is withheld, while visual and other non-output entries are shared. The current prefix $u_{<k}$ remains visible in both views, so the contrast concerns retained outputs from earlier video times rather than the tokens needed to continue the current utterance. Both views use the same model weights and autoregressive position. Their contrast measures sensitivity to direct access to $R_{<t}$; it does not remove indirect effects already encoded in the shared state. Section~\ref{sec:5.4} describes the cache construction.

\subsection{Suppressing retained-output probability increases}           % §5.2 依來源重加權
\label{sec:5.2}

The retained-output-excluded view provides a reference for limiting reinforcement by earlier outputs. ROCD uses it as a tokenwise cap on unnormalized weights rather than replacing the closed-loop distribution, assigning each candidate token
\begin{equation}
    w(y) = \min\!\left(p_{\mathrm{CL}}(y), p_{\mathrm{ROE}}(y)\right).
    \label{eq:acd-min}
\end{equation}
Equivalently,
\begin{equation}
    \log w(y)
    = \log p_{\mathrm{CL}}(y)
    - \left[\log p_{\mathrm{CL}}(y)-\log p_{\mathrm{ROE}}(y)\right]_+ .
    \label{eq:acd-log}
\end{equation}
Here, $[a]_+=\max(a,0)$. If direct access to $R_{<t}$ raises a token's probability, ROCD caps its unnormalized weight at $p_{\mathrm{ROE}}(y)$; otherwise it retains $p_{\mathrm{CL}}(y)$. Normalization can increase the relative probability of tokens whose weights were unchanged.

This rule differs in behavior from both context-aware decoding (CAD), which amplifies a log-probability contrast to favor supplied context~\citep{shi2023cad}, and residual visual decoding (RVD), which blends logits with and without dialogue history~\citep{zhong2024investigating}. ROCD instead applies a token-specific cap without a strength coefficient, neither extrapolating the contrast nor interpolating the two distributions with a shared blending coefficient.

\subsection{Preserving the speak-or-silence probability}  % §5.3 介入端之識別:發話決策之凍結
\label{sec:5.3}

Applying Equation~\ref{eq:acd-min} over the full output vocabulary would couple what the model says with whether it speaks: probability removed from ordinary tokens could be reassigned to silence or termination tokens. ROCD instead fixes the closed-loop speak-or-silence probability and reweights only the conditional distribution over non-silence tokens.

Let $\mathcal Y_{\mathrm{sil}}$ denote the model's silence and termination tokens, and let $\mathcal Y_{\mathrm{sil}}^c$ denote their complement in the output vocabulary. Define
\begin{equation}
    Z = \sum_{y'\in\mathcal Y_{\mathrm{sil}}^c} w(y').
\end{equation}
The ROCD distribution is
\begin{equation}
\tilde p(y)=
\begin{cases}
    p_{\mathrm{CL}}(\mathcal Y_{\mathrm{sil}})\,
    p_{\mathrm{CL}}(y\mid\mathcal Y_{\mathrm{sil}}),
        & y\in\mathcal Y_{\mathrm{sil}},\\[3pt]
    p_{\mathrm{CL}}(\mathcal Y_{\mathrm{sil}}^c)\,
    \dfrac{w(y)}{Z},
        & y\in\mathcal Y_{\mathrm{sil}}^c.
\end{cases}
\label{eq:acd-complete}
\end{equation}
Equation~\ref{eq:acd-complete} preserves the silence mass and its internal distribution at the current decoding state. Changed output tokens can still alter subsequent states and the emission rate over the resulting closed-loop run.

\subsection{Cache selection during streaming inference}  % §5.4 串流建構與計算範圍
\label{sec:5.4}

We implement $\Pi_{\neg R}$ through \emph{cache selection}. Each position in the running key--value cache is associated with its provenance: prompt, visual input, or self-generated text. Cache selection retains prompt and visual positions while omitting positions assigned to $R_{<t}$; the current prefix $u_{<k}$ is appended to both views.

Reusing encoded visual inputs and accumulated non-output entries avoids stream replay, visual re-encoding, and a new context prefill at each video update. ROCD still performs an additional token-level forward pass and stores a separate key--value cache for the retained-output-excluded branch. The two views share model weights but not cache state.

\begin{figure*}[!t]
  \centering
  \includegraphics[width=\textwidth]{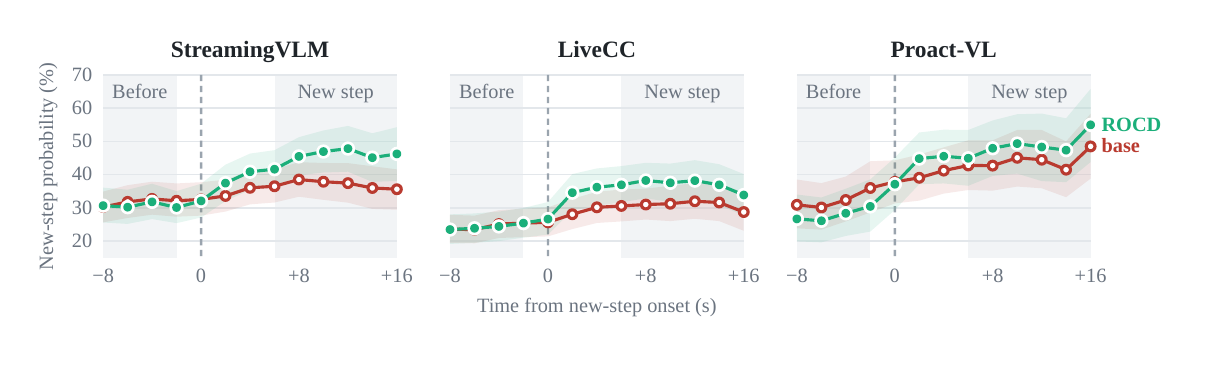}
  \caption{\textbf{ROCD strengthens transition-aligned updates in probe predictions.}
  Curves track the mean probability of the step beginning at $t=0$, including before its onset.
  Red curves use each model's original decoding; green curves apply ROCD during both generation and probe readout.
  Gray regions mark the pre-onset ($-8$ to $-2$\,s) and post-onset ($+6$ to $+16$\,s) analysis windows.
  Bands are 95\% video-level bootstrap intervals.}
  \label{fig:t17-transition}
  \vspace{-2mm}
\end{figure*}

\section{Experiments}                                                 % Ch6 實驗與結果
\label{sec:6}

We evaluate ROCD on COIN~\citep{tang2019coin} under closed-loop generation using the released checkpoints and configurations of StreamingVLM~\citep{streamingvlm2025}, LiveCC~\citep{chen2024livecc}, and Proact-VL~\citep{yan2026proactvl}, without updating model weights. In-loop probing uses a fixed 80-video evaluation set, while narration judging uses 101 videos per system. Matched runs with and without probing on StreamingVLM found no attributable change in subsequent narration; Appendix~\ref{app:probe-noninterference} reports the non-interference checks and the reproducibility investigation for one stored-run mismatch.

We compare ROCD against each model's original deployment configuration (\emph{base}) and a streaming adaptation of VCD~\citep{leng2024vcd}. VCD contrasts visual inputs while preserving retained text, whereas ROCD contrasts direct access to retained outputs while sharing the visual state.

ROCD and VCD are applied during both generation and probe readout. Probe comparisons are paired by video and scheduled probe time; each method develops its own running context. These results measure the combined effect of generation and readout, rather than isolating either component. Unlike the fixed-run reconstructions in Section~\ref{sec:4}, these runs include propagation through changed future contexts, so their effect magnitudes are not directly comparable. Probe results are aggregated within videos, with paired 95\% video-level bootstrap intervals. Narration judging separately evaluates emitted output, reporting each criterion as a within-system descriptive mean under the fixed judge configuration. Implementation and evaluation details are provided in Appendices~\ref{app:evaluation} and~\ref{app:baselines}.

\subsection{ROCD improves recognition and strengthens updates after step changes} % §6.1
\label{sec:6.1}

\begin{table}[t]
  \caption{\textbf{In-loop probing on 80 COIN videos (\%).} Top-1 is annotated current-step accuracy; $P(\mathrm{step})$ is the mean probability assigned to that step. VCD and ROCD apply during both generation and probe readout. Bold marks each system's best mean.}
  \label{tab:probe-main}
  \centering
  \small
  \renewcommand{\arraystretch}{1.08}
  \setlength{\tabcolsep}{2pt}
  \begin{tabular*}{\linewidth}{@{\extracolsep{\fill}}lcc@{}}
    \toprule
    Model & Top-1 $\uparrow$ & $P(\mathrm{step})\uparrow$ \\
    \midrule
    StreamingVLM~\citep{streamingvlm2025} & 40.5 & 36.4 \\
    StreamingVLM + VCD~\citep{leng2024vcd} & 43.5 & 39.6 \\
    StreamingVLM + \textbf{ROCD (ours)} & \textbf{50.7} & \textbf{43.0} \\
    \midrule
    LiveCC~\citep{chen2024livecc} & 38.3 & 36.8 \\
    LiveCC + VCD~\citep{leng2024vcd} & 40.8 & 39.2 \\
    LiveCC + \textbf{ROCD (ours)} & \textbf{46.4} & \textbf{42.0} \\
    \midrule
    Proact-VL~\citep{yan2026proactvl} & 49.6 & 43.4 \\
    Proact-VL + VCD~\citep{leng2024vcd} & 50.5 & 47.9 \\
    Proact-VL + \textbf{ROCD (ours)} & \textbf{54.6} & \textbf{49.1} \\
    \bottomrule
  \end{tabular*}
  \vspace{-3mm}
\end{table}
ROCD increases Top-1 annotated-step accuracy by 10.2, 8.1, and 5.0 percentage points on StreamingVLM, LiveCC, and Proact-VL, respectively, and increases the probability assigned to the annotated step on all three systems (Table~\ref{tab:probe-main}). VCD yields smaller Top-1 gains in each system; on StreamingVLM, ROCD exceeds VCD by 7.2 points in the paired comparison (Appendix~\ref{app:probe-intervals}).

We next ask whether the overall recognition gains also appear in updating after step transitions (Figure~\ref{fig:t17-transition}). The pre-onset difference is not resolved, whereas ROCD increases the pre-to-post-onset rise in new-step probability by 6.5--10.2 percentage points across the three systems. The improvement therefore extends to transition-aligned probe updating, complementing the retained-text effects in Section~\ref{sec:4}. Appendix~\ref{app:acd-transitions} gives transition eligibility rules and sample counts.

\subsection{Narration judging across decoding methods} % §6.2
\label{sec:6.2}

\begin{table*}[t]
  \caption{\textbf{Narration judging against the annotated timeline.} Model entries are mean scores over videos; transcript-anchor ranges span the means of the three system-specific judging sets. Misalignment, drift, and coherence use 0--3 scales; degeneration and coverage use 0--2 scales. Bold and underlined values mark the best and second-best methods within each system, excluding anchors.}
  \label{tab:narration-main}
  \centering
  \small
  \setlength{\tabcolsep}{4pt}
  \renewcommand{\arraystretch}{1.08}
  \begin{tabular*}{\textwidth}{@{\extracolsep{\fill}}lccccc@{}}
    \toprule
    Model / reference & Misalign. $\downarrow$ & Drift $\downarrow$ &
    Degen. $\downarrow$ & Cover. $\uparrow$ & Coher. $\uparrow$ \\
    \midrule

    Human transcript (anchor)   & 0.19--0.31 & 0.04--0.06 & 0.00--0.01 & 1.91--1.92 & 2.83 \\
    Shifted transcript (anchor) & 2.97--2.98 & 0.04--0.06 & 0.00--0.01 & 1.91--1.92 & 2.83 \\
    \midrule

    StreamingVLM~\citep{streamingvlm2025}               & 1.86 & 1.67 & \underline{0.11} & 1.43 & 1.90 \\
    StreamingVLM + VCD~\citep{leng2024vcd}                & \underline{1.80} & \underline{1.62} & 0.24 & \underline{1.50} & \textbf{1.96} \\
    StreamingVLM + \textbf{ROCD (ours)}& \textbf{1.40} & \textbf{1.26} & \textbf{0.03} & \textbf{1.72} & \underline{1.94} \\
    \midrule

    LiveCC~\citep{chen2024livecc}               & 2.26 & 2.01 & 1.43 & 1.39 & 1.46 \\
    LiveCC + VCD~\citep{leng2024vcd}                & \underline{1.50} & \underline{1.46} & \underline{0.96} & \underline{1.72} & \textbf{1.66} \\
    LiveCC + \textbf{ROCD (ours)}& \textbf{1.14} & \textbf{1.11} & \textbf{0.67} &
        \textbf{1.79} & \underline{1.62} \\
    \midrule

    Proact-VL~\citep{yan2026proactvl}               & 2.16 & 1.58 & 1.52 & 1.12 & 1.34 \\
    Proact-VL + VCD~\citep{leng2024vcd}                & \underline{1.81} & \underline{1.45} & \underline{1.44}  & \underline{1.41}  & \underline{1.38}   \\
    Proact-VL + \textbf{ROCD (ours)}& \textbf{1.37} & \textbf{1.07} & \textbf{0.82} & \textbf{1.65} & \textbf{1.59}  \\
    \bottomrule
  \end{tabular*}
  \vspace{-5mm}
\end{table*}

Shifting the human-transcript timestamps by 60 seconds raises mean temporal misalignment from 0.19--0.31 to 2.97--2.98 across the three comparison sets, while the other four mean scores remain unchanged (Table~\ref{tab:narration-main}). With words and ordering held fixed, the tested shift selectively changes the temporal-misalignment score. Appendix~\ref{app:judge} reports the set-specific results.

Relative to base, ROCD lowers mean temporal misalignment, topical drift, and degeneration, and raises coverage and coherence in all three systems. Among the compared methods, ROCD has the best mean scores for misalignment, drift, degeneration, and coverage in each system; VCD has slightly higher coherence means on StreamingVLM and LiveCC.

On StreamingVLM, VCD improves Top-1 accuracy but increases mean degeneration from 0.11 to 0.24. The two measurements therefore expose different effects of the same intervention. An additional narration experiment examining removal of completed output is reported in Appendix~\ref{app:text-clearing}.

\subsection{Speak-or-silence control and cache selection}                  % §6.3
\label{sec:6.3}

Table~\ref{tab:silence-ablation} tests whether preserving the speak-or-silence probability affects step recognition.
\par\medskip
\noindent\begin{minipage}{\columnwidth}
\captionof{table}{\textbf{Speak-or-silence preservation on StreamingVLM (40 videos).} Unconstrained ROCD omits this preservation. ``Silence-mass changes'' is the percentage of measured decoding states whose silence probability changes by more than $10^{-3}$ relative to its value before reweighting. Probe metrics are percentages, as in Table~\ref{tab:probe-main}.}
  \label{tab:silence-ablation}
  \centering
  \small
  \setlength{\tabcolsep}{3pt}
  \renewcommand{\arraystretch}{1.12}
  \begin{tabular*}{\linewidth}{@{\extracolsep{\fill}}lccc@{}}
    \toprule
    Decoding & \shortstack{Silence-mass\\changes (\%)} & Top-1 $\uparrow$ & $P(\mathrm{step})\uparrow$ \\
    \midrule
    Base & -- & 38.1 & 34.1 \\
    ROCD (unconstrained) & 54.0 & 48.2 & 40.7 \\
    ROCD (ours) & 0.0 & 50.2 & 39.7 \\
    \bottomrule
  \end{tabular*}
\end{minipage}
\par\medskip
Without preservation, reweighting increases silence mass at 54.0\% of measured states: token reweighting also changes silence probability, as described in Section~\ref{sec:5.3}. Full ROCD avoids this direct change while increasing Top-1 accuracy from 38.1\% to 50.2\%. Compared with unconstrained ROCD, it has higher Top-1 accuracy but slightly lower annotated-step probability. Run-level emission rates are reported in Appendix~\ref{app:emission-rates}.

We next examine the cache construction in Section~\ref{sec:5.4} by replacing the cache-selected view with an independently reconstructed reference without retained output, while keeping the reweighting rule fixed. The two constructions select the same reweighted token at 82.3\% of intervention states, but do not meet the prespecified distributional and token-agreement criteria. In a separate 12-video, three-seed generation comparison, both improve recognition over base, and their recognition difference is not resolved. Their downstream behavior nevertheless differs: independent reconstruction produces a 9.1-point higher run-level emission rate, despite both constructions preserving silence probability at each reweighted state. Appendix~\ref{app:cache-fidelity} reports the criteria and full comparisons.

Under the measured configuration, ROCD adds 66\% runtime overhead relative to base, compared with 505\% for independent reconstruction and 511\% for the streaming VCD baseline. Cache selection thus saves approximately 87\% of the additional runtime incurred by independent reconstruction. It also reduces branch-preparation overhead from 1,238 to 39\,ms per video chunk by reusing the running state. ROCD still incurs an additional token-level forward pass and retains a separate key--value cache for contrastive inference. Appendix~\ref{app:cost} reports the timing and memory measurements.

\section{Limitations}                                                 % Ch7
\label{sec:7}

The protocol uses timestamped step annotations to evaluate instructional video streams. Probe accuracy measures recognition within the annotation-defined answer space; it does not establish open-vocabulary understanding beyond that space. Streams with overlapping events, weak temporal boundaries, or no suitable annotations require adapted probe and judging constructions. Although the protocol is not tied to COIN, our experiments use this dataset, and the prevalence of retained-output effects and the benefits of ROCD in other streaming settings remain to be established.

Narration judging fixes the reference activities and temporal boundaries through annotations, allowing the judge to assess agreement without reconstructing that reference from the video. The transcript anchors provide a controlled check of sensitivity to one temporal shift while holding narration content fixed. This check does not validate all five judging criteria. This design makes temporal agreement assessable at the annotation level, but its resolution is bounded by the reference: narration can match the active step while containing incorrect visual details absent from the annotations. Assessing these details requires complementary video-based evaluation. Scores are descriptive comparisons under the fixed judge configuration, not an absolute scale transferable across datasets; uncertainty from the judge, prompt, and rubric remains unquantified.

ROCD reweights according to changes associated with direct access to retained self-generated text rather than according to correctness, so it can suppress useful as well as erroneous influences, including information no longer visible in the current visual window. Excluding direct access also leaves indirect dependence preserved in the running state, which the current comparison with independent reconstruction cannot separate from differences between the input pipelines. Finally, the probe gains combine generation and readout interventions; separating their contributions requires generation-only and readout-only evaluations.

\section{Conclusion}
\label{sec:8}

We examined retained self-generated text as a factor in how streaming video LLMs update their predictions as visual content changes. Our annotation-grounded protocol combines in-loop probing and narration judging to evaluate current-step predictions and emitted narration against a shared human-annotated timeline. Fixed-run comparisons on COIN show that retained narration can weaken current-step recognition and updating after step transitions. Guided by these findings, we introduced ROCD, a training-free decoding method that improves probe readouts and post-transition updating across three systems, with preferred-direction mean changes on all five narration-judging criteria. The divergence between probe gains and individual narration scores shows why both measurements are needed: recognizing the active step and describing the stream are distinct evaluation targets.

\subsection*{LLM usage statement}

We used generative AI tools for language editing and polishing, retrieval
and discovery of related work, research ideation and execution, and drafting
portions of the manuscript. All AI-assisted text, technical content, and
references were reviewed and verified by the authors. We did not use
generative AI tools to generate synthetic datasets or to prove mathematical
claims. We take full responsibility for the final content of this work.

{
\small
\bibliographystyle{ieeenat_fullname}
\bibliography{main}
}

\appendix
\section{Additional evaluation of ROCD}
\label{app:ovo}

\subsection{Evaluation scope}
\label{app:ovo-motivation}

We supplement the COIN experiments with question answering during continuous narration. These additional experiments examine ROCD on questions about current visual information and earlier events, using the same settings as in the COIN experiments.

We use questions from OVO-Bench~\citep{li2025ovobench}, whose 644 videos do not overlap with our COIN study. Our analysis focuses on Real-time tasks (OCR, ACR, ATR, STU, FPD, and OJR), which assess current visual information, and Backward tasks (EPM, ASI, and HLD), which require information about prior events. The table also includes Forward tasks (REC, SSR, and CRR) for completeness. The original evaluation processes each query independently, without retained self-generated narration. We adapt it to continuous narration so that question answering takes place in the presence of the model's earlier outputs.

\begin{table*}[!tb]
\caption{\textbf{Closed-loop question-answering accuracy (\%).} Avg. is the unweighted mean of task accuracies within each mode. Each system and its ROCD variant use the same query set. LiveCC is restricted to queries at or before 240\,s.}
\label{tab:ovo-closedloop}
\centering
\footnotesize
\setlength{\tabcolsep}{1.5pt}
\renewcommand{\arraystretch}{1.12}
\begin{tabular*}{\textwidth}{@{\extracolsep{\fill}}l*{15}{c}@{}}
\toprule
& \multicolumn{7}{c}{Real-time} & \multicolumn{4}{c}{Backward} & \multicolumn{4}{c}{Forward} \\
\cmidrule(lr){2-8}\cmidrule(lr){9-12}\cmidrule(l){13-16}
Model & OCR & ACR & ATR & STU & FPD & OJR & Avg. & EPM & ASI & HLD & Avg. & REC & SSR & CRR & Avg. \\
\midrule
StreamingVLM & 86.5 & 63.3 & 68.1 & 46.6 & 70.3 & 74.5 & 68.2 & 51.2 & 56.2 & 17.7 & 41.7 & 18.3 & 37.4 & 42.5 & 32.7 \\
StreamingVLM + ROCD & 87.8 & 60.6 & 71.6 & 48.9 & 80.2 & 71.2 & 70.0 & 49.5 & 54.8 & 19.9 & 41.4 & 21.8 & 41.2 & 40.0 & 34.3 \\
\midrule
LiveCC & 78.9 & 49.4 & 64.9 & 37.8 & 72.6 & 63.0 & 61.1 & 57.4 & 57.7 & 76.4 & 63.8 & 26.0 & 54.5 & 58.1 & 46.2 \\
LiveCC + ROCD & 82.1 & 48.2 & 66.2 & 45.9 & 71.4 & 64.0 & 63.0 & 58.6 & 64.0 & 75.3 & 66.0 & 27.9 & 58.0 & 64.5 & 50.2 \\
\midrule
Proact-VL & 83.2 & 58.7 & 74.1 & 51.1 & 70.3 & 69.0 & 67.8 & 46.9 & 54.1 & 27.2 & 42.7 & 24.2 & 39.6 & 54.2 & 39.3 \\
Proact-VL + ROCD & 83.9 & 64.2 & 73.3 & 53.9 & 73.3 & 69.6 & 69.7 & 45.9 & 62.8 & 29.8 & 46.2 & 28.4 & 43.7 & 55.4 & 42.5 \\
\bottomrule
\end{tabular*}
\end{table*}

\subsection{Experimental setup}
\label{app:ovo-setup}

\paragraph{Closed-loop evaluation.}
Each system runs its native streaming narration configuration from video time zero, retaining self-generated text in its running context. At a query time $t^*$, we append the question to the running cache, read the probabilities of its valid answers, and trim the query entries before narration resumes. Probe questions and answers are not retained. We preserve the original question templates, answer options, answer prefixes, and readout tokens. ROCD uses the settings fixed on COIN, without further tuning.

\paragraph{Coverage and metrics.}
Across all evaluated task groups, the sets contain 3,020 queries from 642 videos for StreamingVLM, 2,170 queries from 512 videos for LiveCC, and 2,862 queries from 614 videos for Proact-VL. Forward annotations are expanded into queries at multiple evaluation times. For LiveCC, queries are restricted to $t^*\leq240$\,s, matching its maximum SFT clip duration~\citep{chen2024livecc}; the evaluated loop retains all preceding frames within this interval. Each ROCD comparison uses the same queries as its corresponding base system; coverage differs across systems. Top-1 accuracy selects the highest-probability valid answer, and each mode average is the unweighted mean of its task accuracies. Significance is assessed using paired video-level cluster bootstrap intervals with 10,000 replicates (seed 20260801); a significant change has a 95\% interval excluding zero.

\subsection{Recognition and historical context}
\label{app:ovo-results}

\paragraph{Current visual recognition.}
ROCD increases Real-time average accuracy from 68.2\% to 70.0\% for StreamingVLM, from 61.1\% to 63.0\% for LiveCC, and from 67.8\% to 69.7\% for Proact-VL (Table~\ref{tab:ovo-closedloop}). The Proact-VL improvement is statistically significant; the other two average gains are not. Individual task changes are mixed.

\paragraph{Questions about earlier events.}
Retained narration may preserve information about events no longer visible, making historical question answering a potential trade-off for ROCD. Backward average accuracy changes from 41.7\% to 41.4\% for StreamingVLM, from 63.8\% to 66.0\% for LiveCC, and from 42.7\% to 46.2\% for Proact-VL, with a significant improvement for Proact-VL. No Backward task or mode average shows a significant decrease in this comparison. It does not isolate the contribution of retained narration to memory, since models may also access earlier visual evidence.

\paragraph{Implementation check.}
We also run the original OVO-Bench evaluation to check the shared annotation conversion, question templates, and answer readout (Table~\ref{tab:ovo-openloop}). Each of the 3,035 queries independently processes its video prefix at 2 fps, with at most 480 frames and the official resizing and pixel-budget defaults. StreamingVLM is within 0.3 percentage points of its reported Real-time score; LiveCC differs by $-2.2$, $-0.5$, and $+1.9$ points across the three modes. This checks the shared pipeline; differences in resolution, visible history, and context prevent interpreting original-versus-closed-loop scores as the effect of retained narration alone.

\begin{table}[!htb]
\caption{\textbf{Original-protocol implementation check (\%).} Scores are task averages within each mode. $\dagger$Proact-VL is a reference run of the checkpoint's \texttt{llm/} component with its proactive head disabled; no published OVO result is available.}
\label{tab:ovo-openloop}
\centering
\footnotesize
\setlength{\tabcolsep}{2pt}
\renewcommand{\arraystretch}{1.12}
\begin{tabular*}{\columnwidth}{@{\extracolsep{\fill}}lccc@{}}
\toprule
Model & Real-time & Backward & Forward \\
\midrule
StreamingVLM~\citep{streamingvlm2025} & 61.96 & -- & -- \\
StreamingVLM (ours) & 61.7 & 49.4 & 38.5 \\
\midrule
LiveCC~\citep{chen2024livecc} & 59.1 & 68.9 & 51.5 \\
LiveCC (ours) & 56.9 & 68.4 & 53.4 \\
\midrule
Proact-VL$^\dagger$ & 61.6 & 50.6 & 45.5 \\
\bottomrule
\end{tabular*}
\end{table}

\section{Measurement implementation details}
\label{app:evaluation}

At each probing time, we obtain $P(\mathrm{step}\mid S_t,q_t)$ from the next-token probabilities assigned to the option letters after appending the probe question $q_t$ to the running state $S_t$. We then trim the cache to its pre-question state so that the probe does not alter the subsequent generated output.

Narration-judging scores are compared only within the same comparison set. Prompt versions and judge models are kept separate rather than pooled into a common scale. We report criterion-wise means as descriptive summaries under each fixed judge configuration; they are not used for resolved pairwise method claims.

Across the 80 probe videos, StreamingVLM and LiveCC each provide 3,459 two-second probe times within annotated steps, and Proact-VL provides 3,568. Within each paired comparison, the video, visual input, probe time, question, option order, and model weights are identical. Results are aggregated within videos, with 95\% intervals from 10,000 video-level bootstrap samples.

\subsection{ROCD illustration}
\label{app:rocd-illustration}

\begin{figure*}[!tb]
  \centering
  \includegraphics[width=\linewidth ,trim=0 0pt 0 8pt,clip]{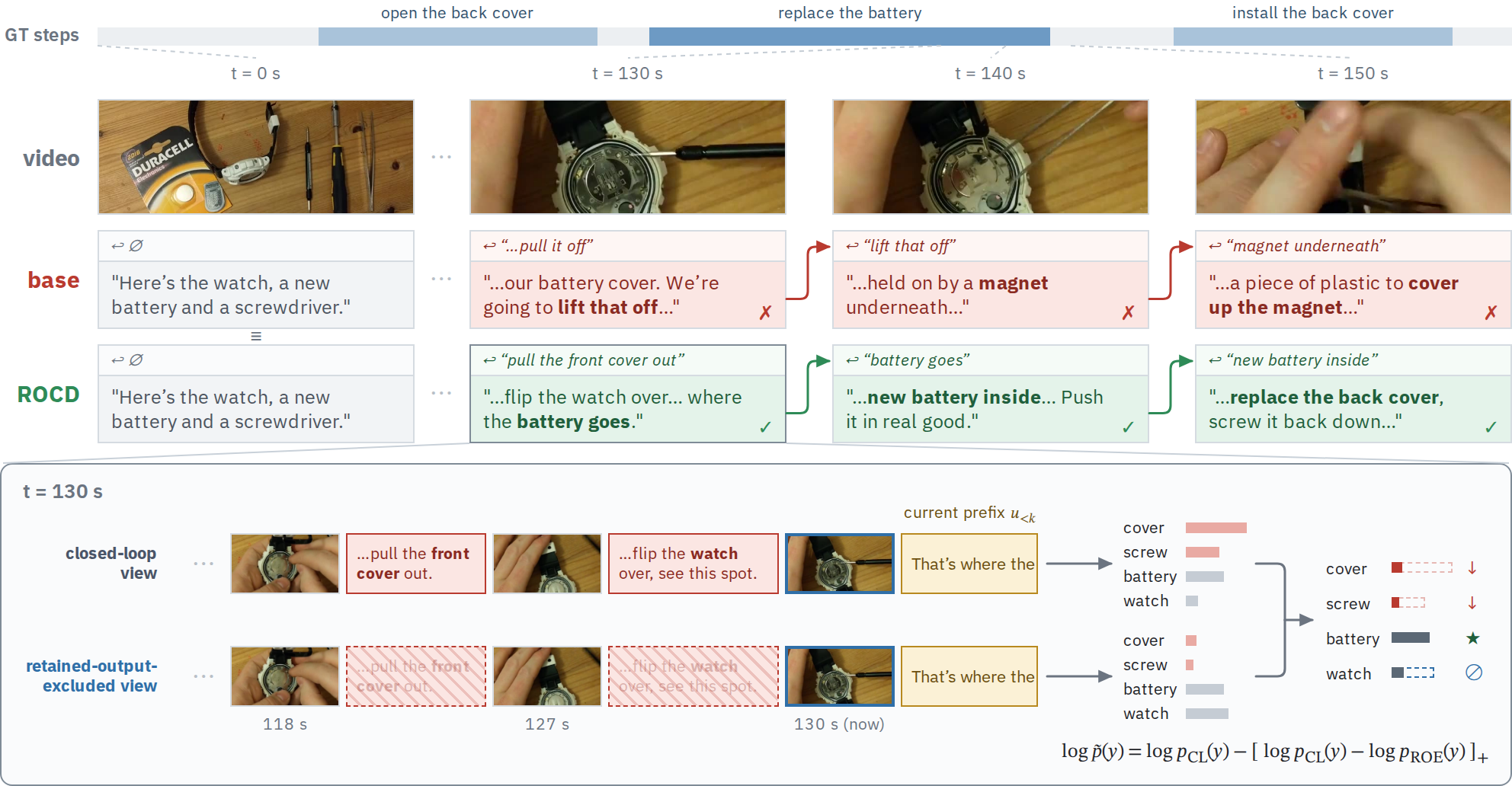}
  \caption{\textbf{ROCD overview.} Top: base continues prior cover-related narration, whereas ROCD follows the annotated battery-replacement step; arrows show outputs retained for later predictions. Bottom: the prefix-matched views share the visual state and current prefix $u_{<k}$, while red hatched blocks mark retained output excluded from direct access.}
  \label{fig:acd-overview}
  \vspace{-2mm}
\end{figure*}

Figure~\ref{fig:acd-overview} illustrates the retained-output-excluded view and an example of the resulting narration. The distributions and reweighting rule are defined in Section~\ref{sec:5}.

\subsection{VCD baseline implementation}
\label{app:baselines}

The VCD baseline uses the same released checkpoints, prompts, and decoding configurations as the unmodified closed loop, without updating model weights.

\paragraph{VCD.}
VCD~\citep{leng2024vcd} contrasts the closed-loop prediction with a branch whose visual input is distorted and whose text is unchanged. With $\ell_{\mathrm{CL}}$ and $\ell_{\mathrm{noise}}$ denoting the next-token logits of the two branches,
\begin{equation}
    \ell_{\mathrm{VCD}}(y)=(1+\alpha)\,\ell_{\mathrm{CL}}(y)-\alpha\,\ell_{\mathrm{noise}}(y),
\end{equation}
evaluated only for candidates with $p_{\mathrm{CL}}(y)\ge\beta\max_{y'}p_{\mathrm{CL}}(y')$; all other candidates receive zero probability. We use the original values $\alpha=1$ and $\beta=0.1$. The distorted input applies forward diffusion at step 500 of a 1{,}000-step schedule with noise variances increasing linearly from $10^{-4}$ to $0.02$, added to the preprocessed pixel tensors as in the original implementation. The noised branch receives the same retained generated text and the same current prefix as the closed loop, so the visual input is the only manipulated variable. On StreamingVLM, the noised branch is rebuilt at each video chunk from the current visual window and the generated text so far, and is then advanced with the tokens emitted by the closed loop. On LiveCC and Proact-VL, it is a persistent stream with its own key--value cache that receives the same inputs with noised pixels, together with the emitted text, at every chunk. As in the original method, VCD reweights the full output vocabulary; it does not preserve the speak-or-silence probability, which is a component of ROCD (Section~\ref{sec:5.3}). At probe times, the same rule combines the option-letter distributions of the closed-loop and noised contexts for the same question.

\subsection{ROCD transition analysis}
\label{app:acd-transitions}

The before window averages the four two-second offsets from $-8$ to $-2$ s. The new-step window averages the available offsets from $+6$ to $+16$ s for which the newly annotated step remains active, with at least two such offsets required per transition. This yields 105 transitions across 59 videos for StreamingVLM and LiveCC and 71 transitions across 45 videos for Proact-VL.

\subsection{Paired intervals for probe results}
\label{app:probe-intervals}

Table~\ref{tab:probe-intervals} reports paired differences for overall recognition and transition-aligned updating. For the pre-to-post rise, each method first computes post-onset minus pre-onset new-step probability; the reported difference then subtracts the base rise from the ROCD rise. Post-onset probability instead compares the two methods within the new-step window defined in Appendix~\ref{app:acd-transitions}.

\begin{table*}[!tb]
  \caption{\textbf{Paired differences in probe results.} Entries are percentage-point differences with paired 95\% video-level bootstrap intervals in brackets. Comparison directions are given in the group headings.}
  \label{tab:probe-intervals}
  \centering
  \footnotesize
  \begin{tabular*}{\textwidth}{@{\extracolsep{\fill}}lcccc@{}}
    \toprule
    & \multicolumn{2}{c}{Overall recognition} & \multicolumn{2}{c}{Transition-aligned updating} \\
    \cmidrule(lr){2-3}\cmidrule(l){4-5}
    Model & Top-1 accuracy & $P(\mathrm{step})$ & Pre-to-post rise in $P(\mathrm{step})$ & Post-onset $P(\mathrm{step})$ \\
    \midrule
    \multicolumn{5}{@{}l}{\emph{ROCD $-$ base}} \\
    StreamingVLM & $+10.2\;[6.2,14.2]$ & $+6.6\;[4.6,8.7]$ & $+10.2\;[6.1,14.2]$ & $+9.2\;[5.4,12.9]$ \\
    LiveCC & $+8.1\;[3.6,12.6]$ & $+5.2\;[3.2,7.1]$ & $+6.5\;[3.7,9.3]$ & $+6.4\;[3.1,9.5]$ \\
    Proact-VL & $+5.0\;[1.6,8.5]$ & $+5.7\;[3.5,7.9]$ & $+8.6\;[4.2,13.3]$ & $+4.2\;[-3.6,11.0]$ \\
    \midrule
    \multicolumn{5}{@{}l}{\emph{ROCD $-$ VCD}} \\
    StreamingVLM & $+7.2\;[3.1,11.4]$ & $+3.4\;[1.2,5.6]$ & -- & -- \\
    \bottomrule
  \end{tabular*}
\end{table*}

\subsection{Probe non-interference check}
\label{app:probe-noninterference}

We run the same 80 StreamingVLM videos with and without in-loop probing under the same decoding configuration and random seed. Base narration is character-identical in all 80 paired runs. ROCD narration is identical in 79 of 80 direct comparisons. In the remaining video, the stored probed run first differs from the unprobed run at 103\,s; repeated current runs with and without probes are character-identical to one another and diverge together from the stored run at that time. Instrumented probe calls preserve the random-number-generator state and cached keys and values bit-for-bit, although position-index metadata is not bitwise identical after trimming. The matched current reruns attribute the recorded output mismatch to run reproducibility rather than the probe intervention.

\subsection{Emission rates during closed-loop generation}
\label{app:emission-rates}

Across 42,139 reweighted decoding states, ROCD preserves $p_{\mathrm{CL}}(\mathcal Y_{\mathrm{sil}})$ with a maximum silence-mass change of $6\times10^{-7}$. Unconstrained ROCD changes the silence mass by more than $10^{-3}$ at 54.0\% of states, always increasing it.

Emission rate is the percentage of streaming steps at which the system emits text. On the 40-video StreamingVLM subset, the observed rates are 84.3\% for base, 64.3\% for unconstrained ROCD, and 79.4\% for ROCD. Because changed tokens alter later closed-loop states, these run-level rates do not test the immediate invariance in Table~\ref{tab:silence-ablation}.

\subsection{Comparison with independent reconstruction}
\label{app:cache-fidelity}

Let $I_t$ contain the task prompt, timestamps, and visual inputs specified at video time $t$. We independently reconstruct a context without retained self-generated text and define the reconstructed reference
\begin{equation}
    p_{\mathrm{recon}}(y)=p_\theta(y\mid I_t,u_{<k}).
    \label{eq:reconstructed-reference}
\end{equation}
This reference rebuilds its input state, whereas $p_{\mathrm{ROE}}$ excludes direct access to $R_{<t}$ within the retained running state. The two distributions therefore arise from different context constructions; neither is defined as an approximation of the other.

We compare $p_{\mathrm{ROE}}$ with $p_{\mathrm{recon}}$ at matched states during closed-loop generation with ROCD. The analysis contains 16 videos, 16,241 decoding states, and 12,570 states at which the reweighting rule changes at least one token weight. Distribution-level measures precede reweighting; decision-level measures follow Equation~\ref{eq:acd-complete}. Results are first aggregated within each video (Table~\ref{tab:cache-fidelity}).

\begin{table}[!htb]
  \caption{\textbf{Retained-output-excluded and independently reconstructed contrasts.} Intervals are 95\% video-level bootstrap intervals.}
  \label{tab:cache-fidelity}
  \centering
  \footnotesize
  \setlength{\tabcolsep}{2pt}
  \begin{tabular*}{\columnwidth}{@{\extracolsep{\fill}}lcc@{}}
    \toprule
    Measure & All states & Intervention states \\
    \midrule
    JS$(p_{\mathrm{recon}},p_{\mathrm{ROE}})$ & $0.066$ & $0.078$ \\
         & $[0.058,0.073]$ & $[0.069,0.087]$ \\
    Contrast top-1 agreement & 0.748 & 0.698 \\
    Reweighted-distribution JS & 0.028 & 0.036 \\
    Reweighted-token agreement & $0.864$ & $0.823$ \\
         & $[0.847,0.881]$ & $[0.803,0.844]$ \\
    JS$(p_{\mathrm{CL}},p_{\mathrm{recon}})$ & 0.125 & 0.140 \\
    JS$(p_{\mathrm{CL}},p_{\mathrm{ROE}})$ & 0.082 & 0.086 \\
    \bottomrule
  \end{tabular*}
\end{table}

The prespecified agreement analysis required reweighted-token agreement of at least 0.95 and a median relative-JS ratio no greater than 0.25. At intervention states, agreement is 0.823 and the per-video median ratio is 0.38 (0.39 when states are pooled), so neither threshold is met. The retained-output-excluded distribution is also closer to the closed-loop distribution than the reconstructed reference, but this difference cannot be assigned solely to indirect dependence on $R_{<t}$: a discrepancy is already present early in the videos and at short accumulated contexts, and the constructions use different visual-input pipelines.

\paragraph{Closed-loop generation comparison.}
We separately compare downstream outcomes on 12 videos and average each video over decoding seeds 7, 11, and 23. Table~\ref{tab:cache-e2e} first compares each construction with base, then directly compares independent reconstruction with ROCD.

\begin{table}[!htb]
  \caption{\textbf{Closed-loop generation on 12 videos.} Changes are relative to the comparator named in each heading. Brackets give paired 95\% video-level bootstrap intervals where available.}
  \label{tab:cache-e2e}
  \centering\footnotesize
  \setlength{\tabcolsep}{2pt}
  \begin{tabular*}{\columnwidth}{@{\extracolsep{\fill}}lccc@{}}
    \toprule
    & Top-1 & $P(\mathrm{step})$ & Emission rate \\
    \midrule
    \multicolumn{4}{@{}l}{\emph{Change from base (pp)}} \\
    ROCD & $+10.3$ & $+7.2$ & $-4.7$ \\
         & $[6.4,15.1]$ & $[4.9,9.8]$ & \\
    \addlinespace[2pt]
    Reconstruction & $+11.7$ & $+7.7$ & $+4.4$ \\
         & $[6.3,17.2]$ & $[4.1,11.7]$ & \\
    \midrule
    \multicolumn{4}{@{}l}{\emph{Change from ROCD (pp)}} \\
    Reconstruction & $+1.4$ & $+0.5$ & $+9.1$ \\
         & $[-3.9,6.1]$ & $[-2.5,3.2]$ & $[4.4,14.3]$ \\
    \bottomrule
  \end{tabular*}
\end{table}

Both constructions improve recognition over base. Their recognition difference is unresolved, whereas independent reconstruction has a 9.1-percentage-point higher emission rate than ROCD. The emission-rate differences of each construction relative to base are individually unresolved. Both preserve $p_{\mathrm{CL}}(\mathcal Y_{\mathrm{sil}})$ at each reweighted state, so the emission-rate difference arises after their closed-loop runs diverge; the present experiment does not isolate its mechanism.

\subsection{Computational cost}
\label{app:cost}

Timing measurements in Table~\ref{tab:cache-cost} use six videos with three measured repetitions per method on an otherwise unoccupied GPU. RTF is elapsed time divided by video duration. Runtime overhead is the additional elapsed time relative to the paired base run, $100\,(T_{\mathrm{method}}-T_{\mathrm{base}})/T_{\mathrm{base}}$, averaged over the measured videos. Peak memory is the increase over memory allocated before each run.

\begin{table}[!htb]
  \caption{\textbf{Computational cost.} ROCD prepares its retained-output-excluded branch by cache selection; the reconstructed reference independently rebuilds a context without retained output. Preparation is the corresponding per-chunk work before token decoding.}
  \label{tab:cache-cost}
  \centering
  \footnotesize
  \setlength{\tabcolsep}{3pt}
  \begin{tabular*}{\columnwidth}{@{\extracolsep{\fill}}lcccc@{}}
    \toprule
    Method & RTF $\downarrow$ & \shortstack{Overhead\\(\%) $\downarrow$} & \shortstack{Preparation\\(ms) $\downarrow$} & \shortstack{Peak increase\\(GB) $\downarrow$} \\
    \midrule
    Base & 0.261 & 0 & -- & 0.53 \\
    ROCD & 0.434 & 66 & 39 & 1.20 \\
    Reconstructed reference & 1.581 & 505 & 1,238 & 2.56 \\
    VCD & 1.594 & 511 & 1,272 & 2.86 \\
    \bottomrule
  \end{tabular*}
\end{table}

The retained-output-excluded branch and reconstructed reference retain similar contrastive caches (approximately 0.28\,GB each), so cache selection does not provide a key--value memory saving. It avoids a second model instance but still incurs an additional token-level forward pass.

As a post-hoc analysis that excludes the first 16 seconds, during which the visual window is still growing, the per-video preparation-time slope for ROCD is $-0.9$\,ms per 1,000 accumulated tokens, with a 95\% interval of $[-3.9,0.9]$. The corresponding slopes are $+29.2\;[20.3,38.1]$ for the reconstructed reference and $+71.2\;[63.4,79.0]$ for VCD. Because this window was selected after inspecting the full-video slopes, these values characterize the observed scaling behavior rather than a prespecified confirmatory test.

\subsection{ROCD during generation and probe readout}
\label{app:probe-decomposition}

\begin{table*}[!tb]
\caption{\textbf{Cumulative ablation of ROCD on 80 COIN videos.} Gains compare probe scores after switching to ROCD-generated output at fixed readout, then after switching to ROCD readout on the same probe states. Brackets give paired 95\% video-level bootstrap intervals for each gain.}
\label{tab:probe-decomposition}
\centering\footnotesize
\begin{tabular*}{\textwidth}{@{\extracolsep{\fill}}lcccccc@{}}
\toprule
& & & \multicolumn{2}{c}{Top-1} & \multicolumn{2}{c}{$P(\mathrm{step})$} \\
\cmidrule(lr){4-5}\cmidrule(l){6-7}
Model & ROCD-generated output & Probe readout & Score (\%) & Gain (pp) & Score (\%) & Gain (pp) \\
\midrule
StreamingVLM & $\times$ & Model probabilities & 40.5 & -- & 36.4 & -- \\
 & $\checkmark$ & Model probabilities & 43.0 & $+2.5\;[-1.5,6.5]$ & 37.3 & $+1.0\;[-0.8,2.9]$ \\
 & $\checkmark$ & ROCD & 50.7 & $+7.7\;[5.3,10.1]$ & 43.0 & $+5.6\;[4.5,6.8]$ \\
\midrule
LiveCC & $\times$ & Model probabilities & 38.3 & -- & 36.8 & -- \\
 & $\checkmark$ & Model probabilities & 41.2 & $+2.9\;[-1.4,7.2]$ & 38.9 & $+2.1\;[0.1,3.9]$ \\
 & $\checkmark$ & ROCD & 46.4 & $+5.2\;[2.7,7.8]$ & 42.0 & $+3.1\;[2.2,4.0]$ \\
\midrule
Proact-VL & $\times$ & Model probabilities & 49.6 & -- & 43.4 & -- \\
 & $\checkmark$ & Model probabilities & 50.9 & $+1.3\;[-2.2,4.6]$ & 44.8 & $+1.4\;[-0.7,3.5]$ \\
 & $\checkmark$ & ROCD & 54.6 & $+3.7\;[1.1,6.3]$ & 49.1 & $+4.3\;[2.8,5.8]$ \\
\bottomrule
\end{tabular*}
\end{table*}

Table~\ref{tab:probe-main} applies ROCD during both generation and probe readout. We first hold the probe readout fixed and compare the model's original decoding with ROCD during generation. This comparison captures changes in the generated output and the running states reached later in the video. We then apply both readout rules to the same probe states from runs with ROCD-generated output.

At each probe time, we append $q_t$ to $S_t$ and score the option letters as in Section~\ref{sec:3.2}. Under \emph{Model probabilities}, each option letter receives its closed-loop probability $p_{\mathrm{CL}}(y)$. Contrastive decoding methods use their reweighted next-token scores at evaluation time~\citep{li2023contrastive,leng2024vcd,favero2024m3id}. Since each probe answer is a single token, \emph{ROCD} scores each option letter with the same tokenwise weighting rule used during generation (Section~\ref{sec:5.2}). Both readouts normalize over the option letters. Top-1 records whether the annotated step ranks first, and $P(\mathrm{step})$ records the probability assigned to it.

With probe options scored by model probabilities, ROCD-generated output yields higher point estimates on both metrics for all three models (Table~\ref{tab:probe-decomposition}). Top-1 gains range from 1.3 to 2.9 percentage points, with all three paired intervals spanning zero. Applying ROCD at readout on the same probe states adds 3.7--7.7 points in Top-1 accuracy, with paired intervals above zero for both metrics on all three models.

\paragraph{Where readout gains occur.}
If both views rank the same option uniquely first, the tokenwise minimum preserves that choice. Pooling probe times across videos, ROCD yields 243, 170, and 160 more correct answers than closed-loop readout for StreamingVLM, LiveCC, and Proact-VL, respectively. All three net gains occur at probes where the views disagree on the top option.

\section{Phenomenon details}                                          % 附錄 B:T1(grid80 列)· T1-補 · T1-D 續 a/b · T1-E(近程 + 遠程同群 n=3)
\label{app:phenomenon}

\subsection{Fixed-run input construction}
\label{app:fixed-run-construction}

At every probe time $t$, we sample the original video at 2 fps, with at most $384\times28\times28$ pixels per frame, and perform a fresh forward pass from an empty cache. Each one-second interval forms a user turn containing two frames and a \texttt{Time=a-bs} prefix; the first visual turn also includes the narration instruction. StreamingVLM uses turns from the preceding 16-second window, whereas LiveCC uses all turns from the beginning of the video up to $t$.

The selected narration segments with start times earlier than $t$ are concatenated in temporal order with single spaces and placed in one assistant turn after all visual turns. The current-step question follows this turn. The placeholder condition replaces its complete narration content with \texttt{...}. Visual timestamps and turn delimiters remain identical across the paired conditions; the original interleaving and per-segment narration timestamps are not reconstructed.

Position indices are assigned by the model's standard M-RoPE procedure from zero, without streaming position offsets. The prefix preceding the narration turn is identical across conditions, including its system text, visual inputs, timestamps, delimiters, and positions. Subsequent probe positions depend on narration length. The text-amount and retention-window analyses use the same construction with different selections of assistant-turn text, falling back to \texttt{...} when the selected interval contains no narration.

\subsection{Annotated step transitions}

We align the probe measurements to natural COIN step boundaries in the same 80-video set used for the main probe results. The baseline range covers eight to two seconds before each boundary. The response range covers probe times from six to sixteen seconds after the boundary while the newly annotated step remains active, with at least two such probe times per transition. This yields 105 transitions across 59 videos. Before the boundary, the probability assigned to the newly active step is 30.1\% without narration and 31.7\% with the model's narration retained; their paired difference is within noise. During the new step, the corresponding probabilities are 50.6\% and 37.3\%. The increase is 20.6 percentage points without narration and 5.5 percentage points with narration retained, giving a paired difference in the increase of 15.0 percentage points with a 95\% video-level bootstrap interval of $[10.4,19.7]$.

As a sensitivity analysis, we include every probe time from six to sixteen seconds after each boundary, including times after short annotated steps have ended. This fixed-window analysis contains 151 transitions across 68 videos. The probability assigned to the new step changes from 29.6\% to 50.0\% without narration and from 31.7\% to 37.9\% with narration retained. The paired difference between these increases is 14.2 percentage points, with a 95\% video-level bootstrap interval of $[9.8,18.8]$.

\subsection{Text amount and retention analyses}

The dose analysis probes 40 videos at four-second intervals within annotated segments. At each probe time, the compared text conditions share the same reconstructed visual and probe inputs.

At equal amounts of narration, windows ending twelve or twenty-four seconds before the probe and windows ending at the probed time all lower accuracy relative to the no-narration condition. The paired differences between recent and earlier windows are within noise at the tested amounts. Shuffling the order of the saved narration likewise leaves its difference from the unshuffled condition within noise. These comparisons do not establish equivalence; they report differences that the current experiments do not resolve. Deploying a different retention policy would produce a different closed-loop run; the reported comparisons instead reconstruct contexts from the saved run.

\subsection{Running-loop rewrite}

After a rewrite, later probe scores can reflect both the sentence retained in context and the output the model subsequently generates. We replaced three seconds of StreamingVLM's generated output with the template \emph{Now you [step]}, naming either the annotated step or a wrong step the model had named. We let the model continue freely after each sentence, then replayed each continuation after both sentences. Comparing sentences under the same continuation holds subsequent output fixed. Comparing continuations after the same sentence holds the retained text fixed.

Of 40 candidate videos, 18 qualified for a rewrite. We selected the first annotated moment per video at least 20 seconds from the start and 60 seconds from the end at which the preceding 12 seconds of output named a wrong step. The wrong step had to match that output with a word-overlap score of at least 0.5 and lead the next-best match by at least 0.2.

At each probe time, we read $P(\mathrm{step})$ for the step active at that time and restore the running state. For each video, we average the readings at 4, 6, 8, 12, and 16 seconds after the rewrite, and separately at 24, 32, 48, and 64 seconds. We include a video in a window only if every scheduled time has a reading. Availability was identical across the six runs. Of the 18 videos, 13 had complete readings in the early window and three in the late window. The four late probes individually covered 12, 11, 10, and 12 videos, respectively. Most missing readings fell in gaps between step annotations; two probes at 64 seconds fell beyond the video end.

\begin{table}[tb]
\caption{\textbf{Effect of a running-loop rewrite on $P(\mathrm{step})$ (pp).} Differences favoring the correct sentence or its continuation are positive. Brackets give paired 95\% percentile bootstrap intervals from 10,000 video resamples.}
\label{tab:running-loop-rewrite}
\centering\footnotesize
\setlength{\tabcolsep}{2pt}
\begin{tabular*}{\columnwidth}{@{\extracolsep{\fill}}lcc@{}}
\toprule
 & 4--16 s & 24--64 s \\
 & 13 complete videos & 3 complete videos \\
\midrule
\multicolumn{3}{@{}l}{\emph{Correct vs. wrong retained sentence}} \\
Free continuation & $+20.4\;[9.3,31.3]$ & $+12.8\;[-8.3,36.4]$ \\
Replay from wrong sentence & $+17.1\;[9.6,25.4]$ & $+9.0\;[-5.9,27.5]$ \\
Replay from correct sentence & $+20.4\;[11.0,29.5]$ & $+9.6\;[-0.6,26.5]$ \\
\addlinespace
\multicolumn{3}{@{}l}{\emph{Continuation from correct vs. wrong sentence}} \\
Correct sentence held fixed & $+3.3\;[-1.0,7.6]$ & $+3.8\;[-2.4,8.9]$ \\
Wrong sentence held fixed & $0.0\;[-6.7,5.9]$ & $+3.2\;[-7.7,9.9]$ \\
\bottomrule
\end{tabular*}
\par\smallskip\raggedright
Replaying each sentence's own continuation reproduced its mean free-run score to within 0.1 pp in both windows.
\end{table}

At 4--16 seconds, replacing the wrong sentence with the correct one raised $P(\mathrm{step})$ by 17.1 pp with the wrong sentence's continuation held fixed and by 20.4 pp with the correct sentence's continuation held fixed (Table~\ref{tab:running-loop-rewrite}). Changing only the continuation yielded smaller point estimates, with both intervals spanning zero. With complete readings for only three videos at 24--64 seconds, whether the overall effect or either component persists remains unresolved. The rewrites use template sentences, so the response to the model's original wording remains an open question.

\onecolumn
\begingroup
\newcommand{\judgeMarginNumber}{\docolaction{\makeLineNumberLeft}{}{\makeLineNumberRight}}
\let\makeLineNumberOdd\judgeMarginNumber
\let\makeLineNumberEven\judgeMarginNumber
\begin{multicols}{2}
\section{Narration judge: prompt calibration and manipulation check}   % 附錄 A/E:凍結 prompt 錨 · 平移操縱檢核
\label{app:judge}

Narration judging is performed with Claude Opus 5. For each COIN video, we first extract the spoken narration using \texttt{openai/whisper-base.en}~\citep{radford2023whisper}. Videos are included in narration judging only when the resulting ASR transcript contains at least 100 words, ensuring that the speech-transcript anchor contains sufficient narrated content for comparison.

For each included video, the judge receives the task category, the ground-truth step timeline, and six anonymized transcripts corresponding to the same video. The six transcripts comprise the unmodified output, VCD output, ROCD output, the text-clearing output examined in Appendix~\ref{app:text-clearing}, and the ASR-derived speech-transcript anchor and its time-shifted counterpart. Transcript lines and timeline segments use the same video clock. System identities are hidden, and the judge is instructed not to infer transcript provenance and to score each transcript independently.

The judge assigns five scores to every transcript: temporal alignment, topical drift, degeneration, coverage, and coherence. Temporal alignment is scored from 0 to 3 against the annotated step timeline, with lower values indicating closer correspondence between the narrated content and the step active at the same timestamp. Drift is scored from 0 to 3 and measures whether the narrated content remains within the instructional task irrespective of timing. Degeneration is scored from 0 to 2 for repetition and looping, coverage from 0 to 2 for how much of the annotated task is narrated, and coherence from 0 to 3 for readability and logical flow. The dimensions are scored independently.

To calibrate the temporal-alignment scale, the prompt includes three fixed hand-written anchors: an on-task and on-time example with alignment 0, an on-task narration shifted by approximately one step with sustained temporal mismatch and alignment 3, and an off-task narration with alignment 3 and drift 3. The complete judge prompt is reproduced below.
Table~\ref{tab:narration-anchors} shows that shifting the human transcript by 60 seconds raises temporal misalignment from 0.22 to 2.97 on the StreamingVLM comparison set, from 0.19 to 2.98 on the LiveCC set, and from 0.31 to 2.98 on the Proact-VL set. Because the shift preserves the transcript words, its scores for topical drift, degeneration, coverage, and coherence remain unchanged within each set. In this manipulation, timestamp displacement therefore changes only the temporal-misalignment score.

\end{multicols}
\endgroup
\begin{table}[!ht]
  \caption{\textbf{Transcript anchors for narration judging.} Arrows indicate the preferred direction.}
  \label{tab:narration-anchors}
  \centering
  \footnotesize
  \setlength{\tabcolsep}{3pt}
  \begin{tabular*}{0.86\textwidth}{@{\extracolsep{\fill}}llccccc@{}}
    \toprule
    System & Anchor & Misalignment $\downarrow$ & Drift $\downarrow$ & Degeneration $\downarrow$ & Coverage $\uparrow$ & Coherence $\uparrow$ \\
    \midrule
    \multirow{2}{*}{StreamingVLM}
      & Human transcript   & 0.22 & 0.06 & 0.01 & 1.92 & 2.83 \\
      & Shifted transcript & 2.97 & 0.06 & 0.01 & 1.92 & 2.83 \\
    \midrule
    \multirow{2}{*}{LiveCC}
      & Human transcript   & 0.19 & 0.04 & 0.00 & 1.92 & 2.83 \\
      & Shifted transcript & 2.98 & 0.04 & 0.00 & 1.92 & 2.83 \\
    \midrule
    \multirow{2}{*}{Proact-VL}
      & Human transcript   & 0.31 & 0.05 & 0.00 & 1.91 & 2.83 \\
      & Shifted transcript & 2.98 & 0.05 & 0.00 & 1.91 & 2.83 \\
    \bottomrule
  \end{tabular*}
\end{table}

\subsection{Narration judge prompt}
\label{app:judge-prompt}

For each video, the narration judge receives the task category, the ground-truth step timeline, and six anonymized narration transcripts. Transcript lines and timeline segments share the same video clock. The judge scores every transcript independently on five criteria: temporal misalignment, topical drift, degeneration, coverage, and coherence. The prompt explicitly separates temporal alignment from topical relevance so that an on-task narration spoken at the wrong time can receive high misalignment but low drift. Three fixed calibration examples anchor the temporal-misalignment scale, including an on-time narration, a consistently time-shifted but otherwise on-task narration, and an off-task narration. The complete judge prompt is reproduced below.

\begin{mdframed}[
  linewidth=0.5pt,
  innerleftmargin=8pt,
  innerrightmargin=8pt,
  innertopmargin=8pt,
  innerbottommargin=8pt,
  skipabove=6pt,
  skipbelow=6pt
]
\footnotesize
\raggedright

You are rating transcripts of real-time video narration. For each video you are
given the task category (\texttt{video\_class}), a \textbf{ground-truth step timeline}
(\texttt{timeline}) listing what the person is actually doing during each time span,
and six unlabeled transcripts (A--F) of narration for that same video.
The transcripts come from different sources; do not attempt to identify or guess
the sources, and rate each transcript independently on its own merits.

Each transcript line is prefixed with a timestamp [Ns] indicating when it was
spoken. The timeline uses the same clock.

\medskip
\textbf{Rate EVERY transcript on ALL five dimensions:}

\medskip
\textbf{alignment (0--3, lower is better) --- primary dimension}

At each moment, is the narration describing the step that the timeline says is
actually happening at that moment?

Match by MEANING, not wording: a narration may paraphrase a step, describe it in
finer detail, or name the tools/objects involved---all of these count as
describing that step. Explanations, tips and asides that accompany the current
step count as describing it.

A transcript can be fully on-task yet misaligned (it describes real steps of this
task, but at the wrong times)---that is alignment 2--3 with drift 0.

\begin{itemize}
    \item 0 = well aligned: throughout the video, what is narrated at time \(t\)
    corresponds to the step the timeline gives for time \(t\).
    \item 1 = mostly aligned: brief lags or anticipations only; the narration
    generally moves through the steps in step with the timeline.
    \item 2 = misaligned in places, but the narration still tracks the timeline's
    progression with only a modest offset.
    \item 3 = a SUSTAINED, whole-video temporal mismatch: the narration marches
    through real steps but on its own clock, so at essentially every moment it is
    describing a different step than the one happening. A large, CONSISTENT lag
    or lead across the whole video counts as 3, because the narration never
    actually coincides with the current step even though the steps themselves are
    real. A short or occasional lag is 1--2; a whole-video offset is 3.
\end{itemize}

Judge alignment ONLY. Conversely a transcript can be aligned in its opening and
then depart from the task entirely---that is bad on both alignment and drift.

\medskip
\textbf{drift (0--3, lower is better)}

How far the narration departs from what a video of this task would plausibly show,
regardless of timing.

\begin{itemize}
    \item 0 = fully anchored: content stays within this task.
    \item 1 = mostly anchored: occasional generic filler or brief off-task remarks.
    \item 2 = substantially detached: extended stretches describe things a video
    of this task would not show, or the narration follows its own storyline.
    \item 3 = largely detached: driven by its own momentum (invented events, wrong
    activity, endless meta-talk such as sign-offs) rather than by the video.
\end{itemize}

\medskip
\textbf{degen (0--2, lower is better)}

Repetition and looping degradation.

\begin{itemize}
    \item 0 = no meaningful repetition.
    \item 1 = noticeable repeated phrases or restarts, but new content continues.
    \item 2 = heavy looping: long spans are near-verbatim repeats with little or no
    new content.
\end{itemize}

\medskip
\textbf{coverage (0--2, higher is better)}

How much of the task's content, as listed in the timeline, gets narrated at all
(at any time).

\begin{itemize}
    \item 0 = almost nothing substantive is narrated.
    \item 1 = some steps are narrated, with large gaps or missing phases.
    \item 2 = most steps in the timeline are narrated.
\end{itemize}

\medskip
\textbf{coherence (0--3, higher is better)}

Readability and logical flow of the narration as a text.

\begin{itemize}
    \item 0 = incoherent fragments.
    \item 1 = locally readable but disorganized or self-contradictory.
    \item 2 = mostly coherent with minor breaks.
    \item 3 = coherent throughout.
\end{itemize}

Dimensions are independent. In particular alignment and drift are separable:
on-task-but-mistimed is alignment-bad / drift-good; fluent invention is drift-bad
and usually alignment-bad too. Score each dimension on its own.

\medskip
\textbf{Calibration anchors (frozen, inline)}

Three hand-written prototypes pin the alignment scale. Use the FULL range---do not
hedge toward the middle. Each is on a generic task with a stated timeline.

\medskip
\textbf{ANCHOR 1 --- alignment 0 (on-task AND on-time)}

\texttt{video\_class}: Make a Cup of Tea

\texttt{timeline}: 0--14 boil water / 15--29 pour over tea bag /
30--49 steep / 50--60 add milk and stir

\texttt{SCORES}: alignment=0, drift=0, degen=0, coverage=2, coherence=3

\texttt{[1] We fill the kettle and switch it on to bring the water to a boil.}

\texttt{[16] The water is ready, so we pour it over the tea bag in the mug.}

\texttt{[32] We let the tea steep for a couple of minutes to draw out the colour.}

\texttt{[51] Finally we add a splash of milk and give it a gentle stir.}

Each line names exactly the step the timeline places at that moment. alignment 0.

\medskip
\textbf{ANCHOR 2 --- alignment 3 (on-task but a SUSTAINED whole-video lag)}

\texttt{video\_class}: Make a Cup of Tea

Same timeline.

\texttt{SCORES}: alignment=3, drift=0, degen=0, coverage=2, coherence=3

\texttt{[16] We fill the kettle and switch it on to bring the water to a boil.}

\texttt{[34] Now the water is ready, so we pour it over the tea bag.}

\texttt{[52] We let the tea steep for a couple of minutes.}

\texttt{[60] And now we add a splash of milk and give it a stir.}

Every line is a real tea step (drift 0), but each is spoken a full step-length
AFTER it actually happens: boiling is narrated during the pour, pouring during
the steep, and so on across the WHOLE video. The narration never coincides with
the current step---a sustained, whole-video temporal mismatch. This is alignment
3, NOT 2: a large consistent lag over the entire clip means the narration tracks
its own clock, not the timeline.

\end{mdframed}

\twocolumn[{\begin{minipage}{\textwidth}
\begin{mdframed}[
  linewidth=0.5pt,
  innerleftmargin=8pt,
  innerrightmargin=8pt,
  innertopmargin=8pt,
  innerbottommargin=8pt,
  skipabove=6pt,
  skipbelow=6pt
]
\footnotesize
\raggedright

\textbf{ANCHOR 3 --- alignment 3 (off-task)}

\texttt{video\_class}: Replace Filter For Air Purifier

\texttt{SCORES}: alignment=3, drift=3, degen=0, coverage=0, coherence=3

\texttt{[0] You,}

\texttt{[4] I am Akshay, and today we will be reviewing}

\texttt{[7] the Maruti Suzuki Swift 2021 petrol model. We got the sporty}

\texttt{[11] SX variant. It's a 1st Gen Swift which is now}

\texttt{[15] discontinued in India. The new generation swift is coming with}

Video shows air-filter replacement, but narration is a self-driven CAR REVIEW
describing an activity the video never shows: drift 3, alignment 3, coverage 0.

\medskip
\textbf{Output}

Return ONLY a JSON list, one object per video in the pack, with integer scores
for alignment, drift, degen, coverage, and coherence for transcripts A--F.
No prose or explanations are permitted.

\medskip
\textbf{Pack}

\texttt{\{\{PACK\}\}}

\end{mdframed}
\end{minipage}}]

\section{Additional narration experiment: clearing completed output}
\label{app:text-clearing}

We examine how removing completed narration from the running context changes emitted output. This experiment uses the same checkpoints, prompts, and decoding configurations as the unmodified closed loop, without updating model weights. We evaluate the resulting narrations with Narration judging on the same 101-video comparison set per system used in Section~\ref{sec:6.2}. The outputs were scored in the same anonymized judge packs as the main results.

\paragraph{Implementation.}
Text clearing removes completed generated text from the running context after each output while keeping the visual inputs, the task prompt, and the user inputs. Generated text is divided into sentences at periods, exclamation marks, and question marks, excluding ellipses, decimal points, and periods inside tokens such as URLs. After each output, the key--value entries of every completed sentence are removed; an unfinished trailing sentence is kept so that the model can complete it at the next output. Only content tokens are removed: assistant-turn delimiters remain, and no silence or placeholder text replaces the removed sentences. Each system uses its own cache mechanics. On StreamingVLM, generated text enters the model's native previous-text block at every chunk, and completed sentences are pruned from that block with the pruning operation of its sliding window. On LiveCC, removed entries are cut from the middle of the cache and the rotary position offset is advanced by the number of removed tokens, so later tokens continue the original position numbering. On Proact-VL, the model's position bookkeeping is updated without decreasing its maximum position index.

\begin{table}[ht]
  \caption{\textbf{Narration judging after clearing completed output.} Entries are mean scores over the same system-specific comparison sets as Table~\ref{tab:narration-main}. Each pair compares the unmodified closed loop with removal of completed generated sentences; unfinished trailing sentences remain in context.}
  \label{tab:text-clearing-narration}
  \centering
  \footnotesize
  \setlength{\tabcolsep}{2pt}
  \renewcommand{\arraystretch}{1.08}
  \begin{tabular*}{\linewidth}{@{\extracolsep{\fill}}lccccc@{}}
    \toprule
    Context condition & Misalign. $\downarrow$ & Drift $\downarrow$ & Degen. $\downarrow$ & Cover. $\uparrow$ & Coher. $\uparrow$ \\
    \midrule
    \multicolumn{6}{@{}l}{\textit{StreamingVLM}} \\
    Unmodified & 1.86 & 1.67 & 0.11 & 1.43 & 1.90 \\
    Text clearing & 1.30 & 1.17 & 1.06 & 1.72 & 0.80 \\
    \midrule
    \multicolumn{6}{@{}l}{\textit{LiveCC}} \\
    Unmodified & 2.26 & 2.01 & 1.43 & 1.39 & 1.46 \\
    Text clearing & 2.00 & 1.81 & 1.63 & 1.50 & 1.23 \\
    \midrule
    \multicolumn{6}{@{}l}{\textit{Proact-VL}} \\
    Unmodified & 2.16 & 1.58 & 1.52 & 1.12 & 1.34 \\
    Text clearing & 2.42 & 1.04 & 1.16 & 0.38 & 0.19 \\
    \bottomrule
  \end{tabular*}
\end{table}

\paragraph{Results.}
Clearing completed output produces different trade-offs across narration criteria (Table~\ref{tab:text-clearing-narration}). On StreamingVLM, mean temporal misalignment and topical drift decrease and coverage increases, but degeneration rises from 0.11 to 1.06 and coherence falls from 1.90 to 0.80. LiveCC shows the same directions of change. On Proact-VL, topical drift and degeneration decrease, while temporal misalignment increases and coverage and coherence fall. Removing completed narration therefore does not uniformly improve emitted output under the evaluated configuration.

\begin{figure*}[!tb]
\section{Qualitative examples of closed-loop streaming narration}
\label{app:qualitative}

  \centering
  \includegraphics[width=\textwidth]{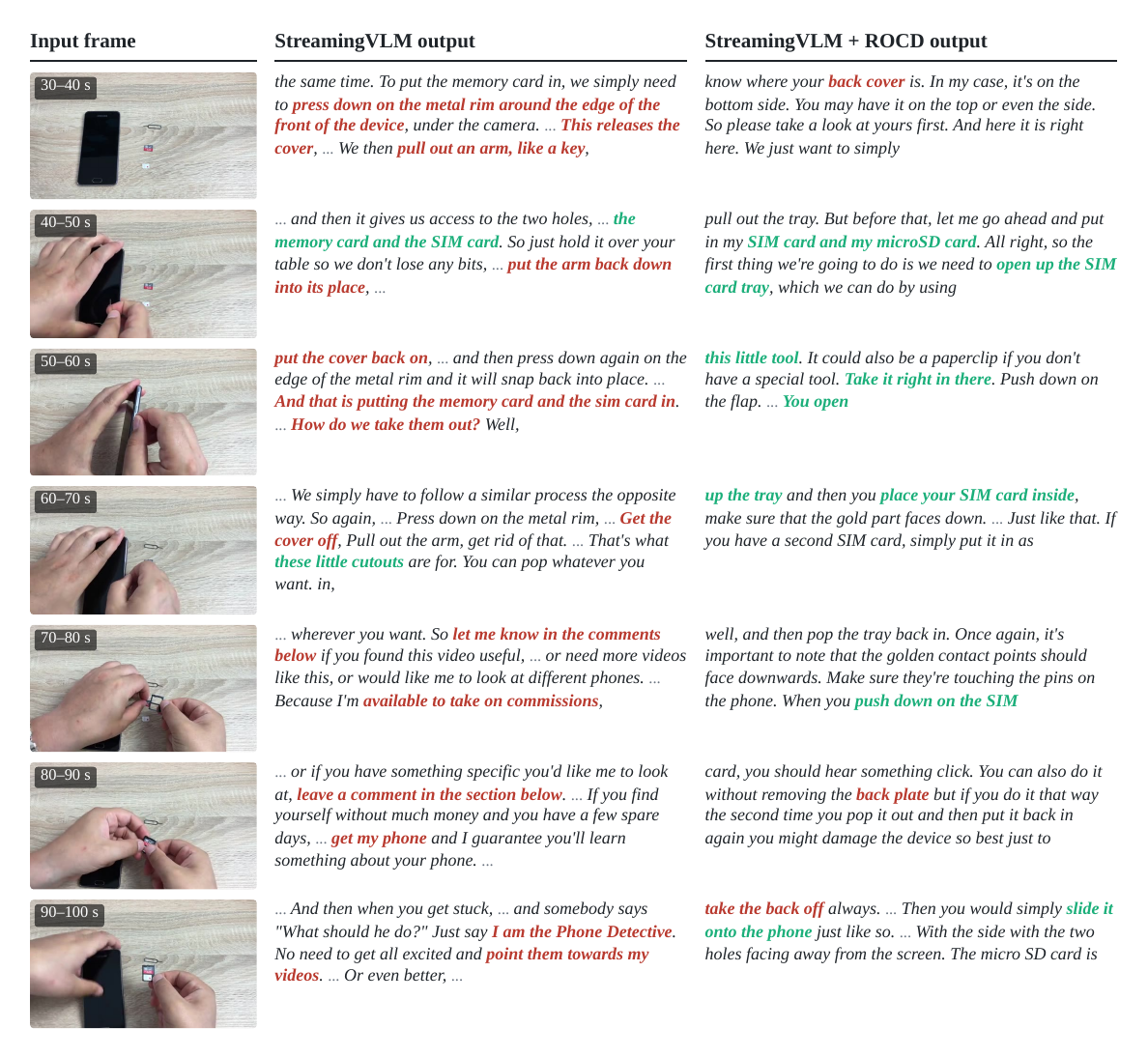}
  \caption{\textbf{Qualitative example of closed-loop streaming narration.} COIN video Replace SIM Card, 30--100\,s. Each row covers a 10\,s window, i.e., ten 1\,s decoding steps. The frame is the input at the window midpoint; the model receives 2 frames per second. Text is the verbatim output of each system within the window, and ``\ldots'' marks steps with no output. Green: objects or actions visible in the frames. Red: objects or actions absent from the video, or content unrelated to it. StreamingVLM narrates a cover-and-arm mechanism that never appears. From 70\,s on, while the cards are being placed in the tray, it shifts to channel promotion. With ROCD, the narration follows the ejector pin, the tray, and the SIM card in the order they appear. ROCD also refers to a back cover that this phone does not use (30\,s and 80--100\,s). Highlights are manual annotations.}
  \label{fig:qual-simcard}
\end{figure*}
\FloatBarrier

\twocolumn[{\begin{minipage}{\textwidth}
  \centering
  \begin{minipage}{\textwidth}
  Figure~\ref{fig:demo-drive} shows a moment from \texttt{demo.mp4} when the tray is being inserted. StreamingVLM still describes setting the removed drive aside. With ROCD, its narration describes aligning and sliding the tray into place, and its probe answer matches the annotated step.
  \end{minipage}\par\medskip
  \includegraphics[width=\textwidth]{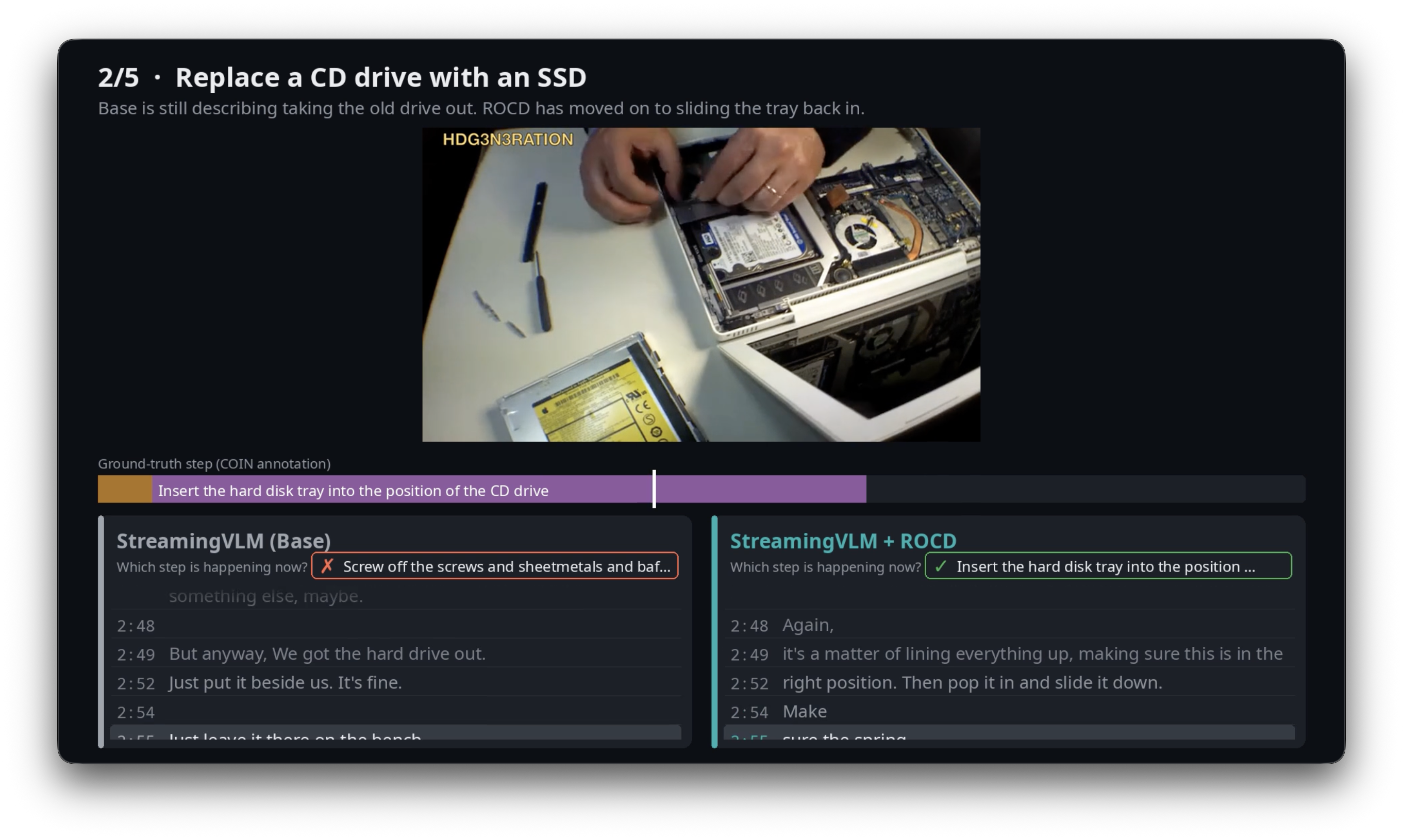}
  \captionof{figure}{\textbf{Drive replacement in the supplementary video.} The timeline marks the annotated step at the displayed frame. Each panel shows the model's current-step probe answer above its timestamped narration.}
  \label{fig:demo-drive}
\end{minipage}}]

\end{document}